\documentclass[10pt,twocolumn,letterpaper]{article}

\usepackage[pagenumbers]{cvpr}

\usepackage{cuted} 

\usepackage{currfile} 

\usepackage{caption} 

\makeatletter
\renewcommand\paragraph{\@startsection{paragraph}{4}{\z@}{1.5ex \@plus .5ex \@minus .2ex}{-1em}{\normalfont\normalsize\bfseries}}
\makeatother

\usepackage{amsthm}
\usepackage{float}

\usepackage{multirow}
\usepackage{colortbl}
\definecolor{oursrow}{gray}{0.9}
\newcommand{\ours}{\rowcolor{oursrow}}
\newcommand{\tabstyle}{\renewcommand{\arraystretch}{1.15}}
\newsavebox{\fitbox}
\newcommand{\fittab}[4]{\begingroup\setlength{\tabcolsep}{0pt}\sbox{\fitbox}{\begin{tabular}{#3}#4\end{tabular}}\setlength{\tabcolsep}{\dimexpr(#1-\wd\fitbox)/#2\relax}\begin{tabular}{#3}#4\end{tabular}\endgroup}
\newtheorem{proposition}{Proposition}

\definecolor{linkblue}{rgb}{0.21,0.49,0.74}
\usepackage[pagebackref,breaklinks,colorlinks,allcolors=linkblue]{hyperref}

\makeatletter
\patchcmd{\@maketitle}{\vspace*{24pt}}{\vspace*{15pt}}{}{\PackageError{ruleredit}{Title spacing patch failed}{Check the title definition.}}
\makeatother

\title{RulerEdit: Quantitative Image Editing via 3D Rulers}

\author{Jinglin Chen, Shiyi Zhang, Zetong Zhao, Shilin Ma, Yansong Tang\thanks{Corresponding author.}\\
Tsinghua Shenzhen International Graduate School, Tsinghua University\\
{\tt \small \{chenjinglin26@mails.,sy-zhang23@mails.,tang.yansong@sz.\}tsinghua.edu.cn}\\
}

\begin{document}
\setcounter{footnote}{1} 
\maketitle

\begin{strip}
\vspace{-50pt}
\centering
\includegraphics[width=\linewidth]{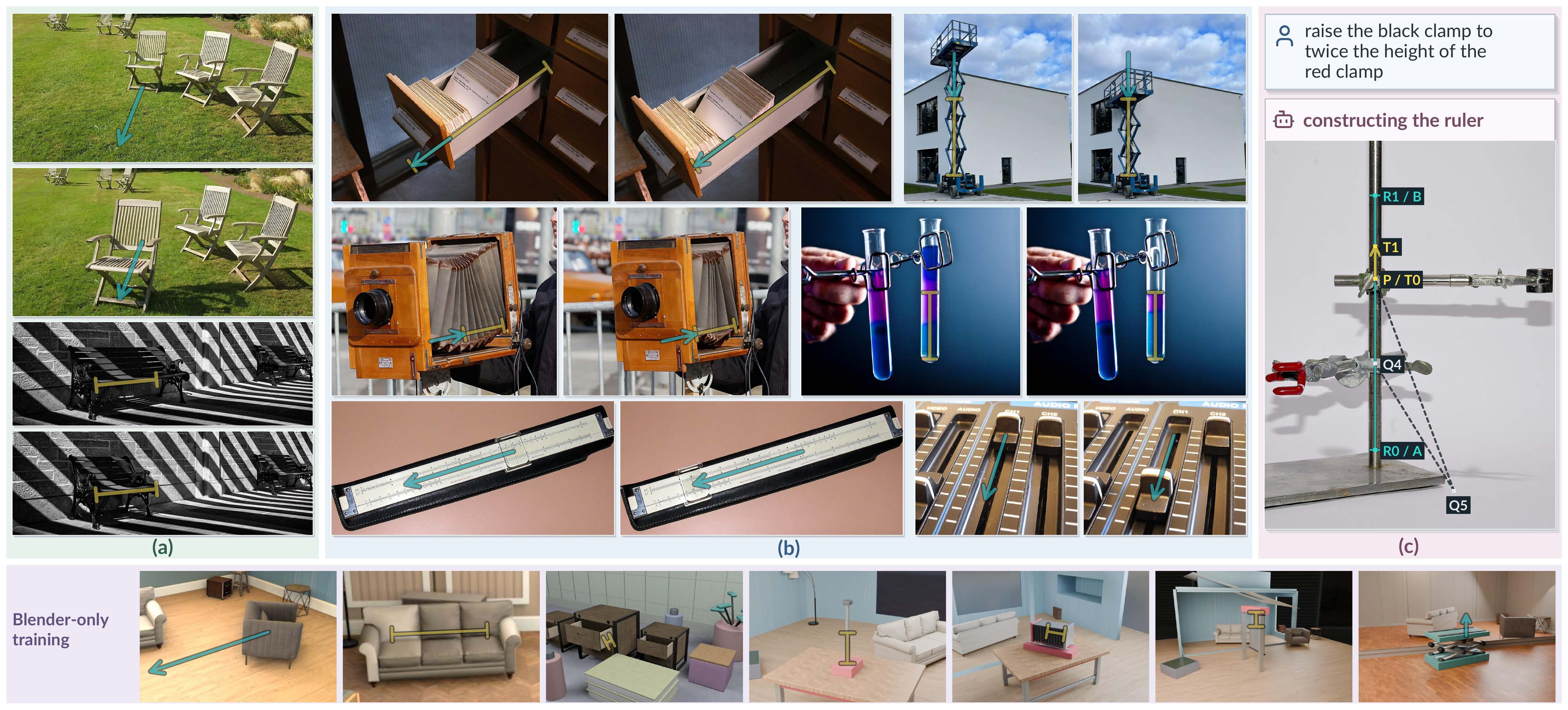}
\captionsetup{hypcap=false}
\vspace{-4pt}
\captionof{figure}{RulerEdit edits real images according to 3D rulers. (a) Whole-object translation and resizing. (b) Edits beyond whole objects. In (a) and (b), each pair shows the source image and the result, with the target ruler overlaid on both: teal arrows denote displacement rulers and yellow bars denote span rulers. (c) The ruler constructed by an agent for the request at the top, with the reference ruler $R_0R_1$, the direction $A\to B$, the anchor $P$, and auxiliary measurement points $Q_4,Q_5$. Bottom: all training data are rendered in Blender.}
\captionsetup{hypcap=true}
\label{fig:\currfilebase}%
\end{strip}

\begin{abstract}
Current image editing models follow the semantics of instructions but cannot change an object by a user-specified 3D length. We attribute this to a lack of spatial intelligence: 2D editing models learn only on the image plane and cannot measure or follow lengths in 3D. We propose RulerEdit for quantitative image editing. RulerEdit first converts the editing request into a target ruler in 3D space and then renders it into depth-aware visual cues, namely a shifted scene that describes the motion and a swept surface that describes the final shape, which guide the editing model. Since a single image carries no absolute scale, the ruler length is defined relative to a reference ruler in the same image, and a user or an agent constructs the ruler by picking five points on visible surfaces, which are lifted to 3D with monocular depth. Trained only on procedurally generated Blender data, RulerEdit directly edits real photographs. We also introduce RulerBench to evaluate quantitative editing. Compared with other editing models, RulerEdit edits sizes more accurately and achieves clearly lower errors on multiple metrics. Project page: \url{https://cjl196.github.io/RulerEdit-page/}.
\vspace{-6pt}
\end{abstract}    
\section{Introduction}
\label{sec:intro}

Many applications require quantitative image editing, from previewing a sofa moved by a given distance in interior design to showing a product in different sizes in e-commerce. Instruction-based editing models~\cite{brooks2023instructpix2pix,wu2025qwenimage,google2025nanobanana,openai2025gptimage} reliably follow semantics such as ``move'' or ``pull out,'' but fail once the instruction contains a number: the direction may be correct, yet the magnitude of the edit is nearly random.

We attribute this failure to a lack of spatial intelligence. Such a length is a quantity in 3D, and its extent in an image depends on depth and perspective, whereas editing models learn only on the 2D image plane and cannot measure in 3D; they fail even at the simpler ``move by 80 pixels.'' We therefore do not ask the editing model to measure. Instead, we first measure the request as a ruler in 3D and then let the model follow it, a paradigm we call measure-then-edit.

Constructing this ruler poses two challenges. First, a single image carries no absolute scale, so the ruler measures relative length: it defines the target length as a ratio to a reference segment in the scene, which makes it insensitive to the scale error of monocular depth. Second, a 3D ruler is hard to specify on a 2D photograph: a direction on the screen corresponds to infinitely many 3D directions, and the endpoints of the ruler may float in mid-air. We therefore let a user or an agent pick five points on visible surfaces and lift them to 3D with monocular depth: two points give the unit, two give the direction, and one serves as the anchor, which uniquely determines a 3D ruler (\cref{fig:teaser}(c)).

\begin{figure*}[t]
\centering
\includegraphics[width=\linewidth]{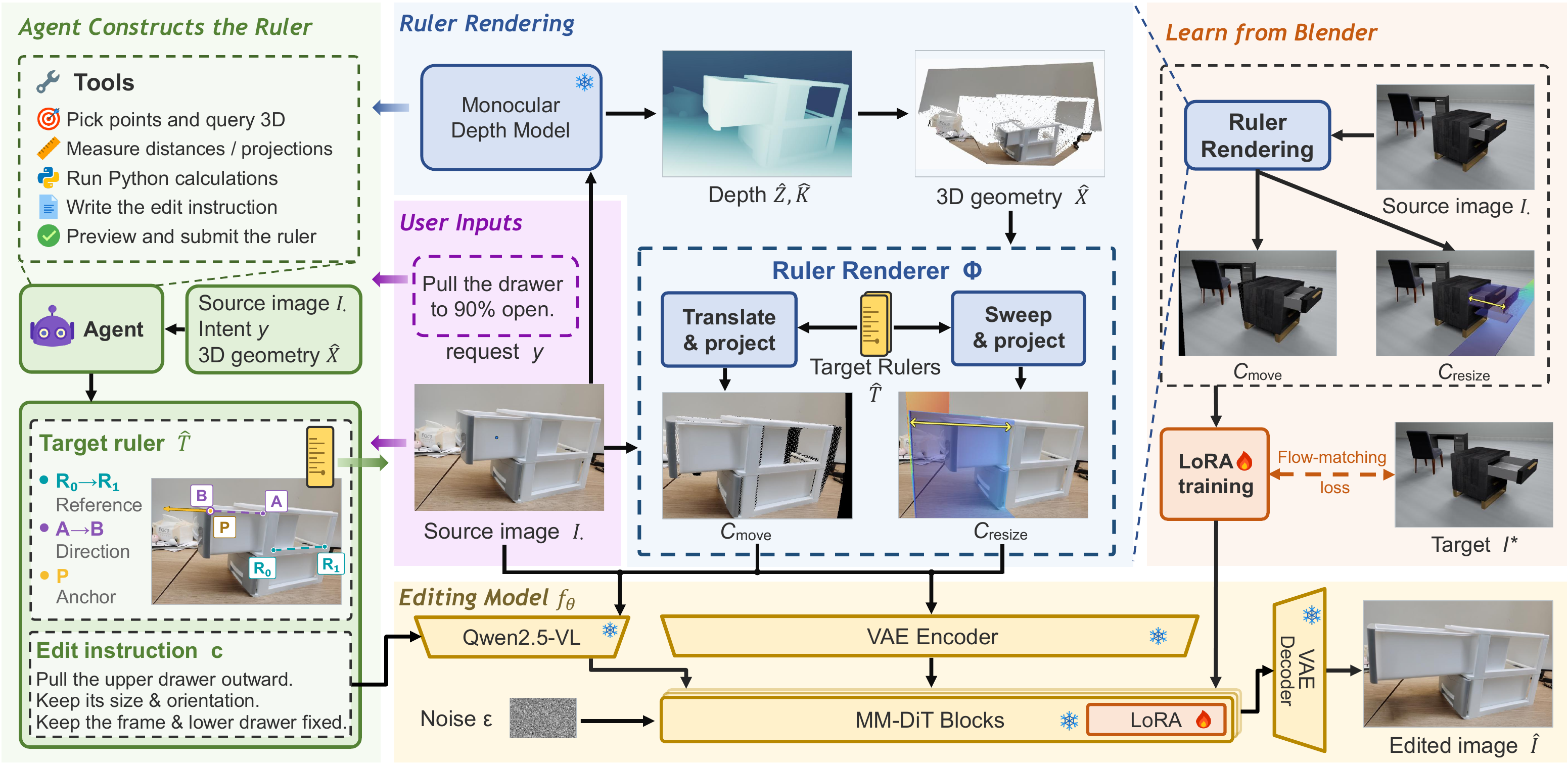}
\caption{Overview of RulerEdit. The agent measures the source image with the predicted geometry $\hat X$ and outputs the five-point control and an edit instruction. The target ruler $\hat T$ built from the control is rendered into two visual cues that condition the editing model. Only the LoRA (flame) is trained, on Blender data only; snowflakes mark frozen modules.}
\label{fig:method}
\end{figure*}

This 3D ruler cannot simply be passed to the editing model as a 2D line or arrow, which cannot express depth. We instead render its 3D effect back into the image as depth-aware visual cues. The \emph{shifted scene} translates all scene points along the ruler and reprojects them into the image. The \emph{swept surface} sweeps the target ruler across the scene and colors it by depth, naturally accounting for perspective to mark the exact extent the part should occupy after editing (\cref{fig:method}). Geometry thus converts 3D lengths into pixel lengths, and the editing model only turns the rendered coarse geometry into a realistic image.

Training such a model requires many before-and-after image pairs with exactly known edit lengths, which are nearly impossible to collect at scale in the real world. We procedurally generate 10k pairs in Blender, covering whole-object translation, whole-object resizing, and more than twenty mechanisms such as drawers, telescoping tubes, liquid levels, and roller blinds, and use them to fine-tune Qwen-Image-Edit~\cite{wu2025qwenimage}. Trained without any real image, the model directly edits real photographs (\cref{fig:teaser}(a)(b)).

For evaluation, we build RulerBench, which contains before-and-after photographs captured from a fixed viewpoint with tape-measured ground-truth lengths, together with a synthetic split rendered in Blender. On both splits, RulerEdit edits sizes more accurately than general-purpose editing models and geometry-driven editing methods, with clearly lower errors on multiple metrics. Given the ground-truth ruler, its size error is close to the error of the measurement itself, and with rulers constructed by the agent, it also edits accurately end to end.

The contributions of this paper can be summarized as: (1) We define quantitative image editing and build RulerBench to evaluate the 3D error of edits. (2) We propose RulerEdit, which constructs the editing request as a 3D target ruler and renders it into visual cues, bringing spatial intelligence to 2D image editing models. (3) We show that this spatial intelligence can be learned solely from Blender renderings and generalizes to real photographs.

\section{Related Work}
\label{sec:related}

\paragraph{Geometry-driven image editing.}
Some methods specify the goal on the image plane through 2D target boxes~\cite{yu2025objectmover,xiao2026spatialedit}, dragging~\cite{pan2023draggan,shi2024dragdiffusion,mou2024dragondiffusion,ling2024freedrag,zhang2025gooddrag,lu2024regiondrag,shi2024lightningdrag,shin2024instantdrag}, depth-aided dragging~\cite{koo2025flowdrag,pu2025geodrag}, or part dragging~\cite{li2024dragapart,li2024puppetmaster}. A drag length or box size can express a size requirement, but only in pixels, without metric meaning in 3D. Other methods lift the masked object to 3D geometry or features with estimated depth, transforms it, and reprojects or renders the result to guide generation~\cite{pandey2024diffusionhandles,sajnani2024geodiffuser,zhu2025freefine,cheng20253dfixup,he2026geoedit,xu2026phyedit,yenphraphai2024imagesculpting,xie2026objectmorpher}. These methods focus on perspective-consistent edits and take the transformation directly from the user, leaving quantitative requirements on 3D length unexplored. Still others render the 3D bounding box of the object as a condition~\cite{wang2026boxctrl,bhat2026thinkinginboxes,omran2025controllable3dplacement}. A box describes the pose and extent of the whole object and must be set up before editing, so these methods require a box accurately aligned with the object, and editing a part further requires an accurate model of that part~\cite{fang2024padiffusion}. RulerEdit brings quantitative 3D lengths into image editing and renders it as a 3D ruler. The ruler encodes only the edit itself and needs no mask or bounding box of the edited content, so one representation covers whole objects, movable parts, and deformable entities such as liquids and curtains alike.

\paragraph{Quantitative spatial intelligence.}
Generative models struggle with metric quantities: changing the numbers in an instruction barely affects the output~\cite{wang2025genspace}, and objects are often generated at implausible sizes relative to the scene~\cite{li2026genscale}. Prior quantitative editing methods specify the edit by numeric parameters~\cite{michel2023object3dit,oztas2026ropemover}, pose tokens~\cite{wu2024neuralassets,ruan2026ctrlshift}, or numeric text~\cite{zhu2026gsibench}; the numbers must come from the user, and the edits are limited to rigid transformations of whole objects. In perception, vision-language models handle relative spatial relations much better than metric quantities~\cite{chen2024spatialvlm,cheng2024spatialrgpt,wu2026reconspatial}, and agents that call 3D reconstruction and geometry tools narrow this gap~\cite{luo2026pyspatial,zhang2026think3d,cho2026spatialclaw,gong2026sagent2}. This spatial ability now suffices to act on the physical world: GPT-6-astra operates robot arms directly by outputting end-effector coordinates from camera views~\cite{menon2026robocurve,jia2026agentaspolicy,zhou2026gptgear}, yet it has not been applied to image editing. RulerEdit uses GPT-6-astra as the ruler-construction agent and lets the editing model only follow the rendered ruler, decoupling measurement from editing so that each is handled by the component suited to it.
\section{Method}
\label{sec:method}

\subsection{Problem Formulation and Framework}
\label{sec:problem}

\paragraph{Task.}
Given an image $I$ and an editing request $y$, quantitative image editing generates an image $\hat I$ in which the edited object or part changes along the direction and by the 3D length $\ell$ specified by $y$, while everything else stays unchanged. Since a single image carries no absolute scale, $\ell$ is expressed relative to a reference ruler $R_0R_1$ in the scene as $\ell=rd$, with $d$ its 3D length and $r$ a ratio.

\paragraph{Target ruler.}
We represent the goal of an edit as a directed 3D segment $T=(T_0,T_1)$ of length $\ell$, called the target ruler, whose direction is the direction of motion or extension. For translation, $T$ is the displacement of a point on the part; for resizing, $T$ is the span of the part along this direction after editing. Edits beyond whole objects, such as pulling out a drawer, combine the two.

\paragraph{Framework.}
Let $X$ denote the map that lifts a pixel $\mathbf p=(u,v)$ to a 3D point under the true geometry, and let $\hat X(\mathbf p)=\hat Z(\mathbf p)\hat K^{-1}[u,v,1]^\top$ be the map given by the monocular depth $\hat Z$ and the predicted intrinsics $\hat K$. Let $\mathcal C=(R_0,R_1,P,A,B;\,r,\alpha)$ denote five pixels on the image together with two scalars (\cref{sec:five_point}). RulerEdit measures, then edits:
\begin{equation}
\begin{gathered}
(\mathcal C,c)=\mathrm{Agent}(I,y;\hat X),\qquad \hat T=\mathrm{Ruler}(\mathcal C;\hat X),\\
\hat I=f_\theta\big(I,\,c,\,\Phi(\hat T;\hat X,I)\big).
\end{gathered}
\label{eq:overview}
\end{equation}
The agent or the user converts the request into the five-point control $\mathcal C$ and a number-free edit instruction $c$ (\cref{sec:agent}), a deterministic formula constructs the target ruler $\hat T$ (\cref{sec:five_point}), $\Phi$ renders it into a shifted scene and a swept surface (\cref{sec:cues}), and the editing model $f_\theta$ generates the image (\cref{sec:model}, \cref{fig:method}). \Cref{sec:equivalence} shows that $\hat T$, built in the predicted geometry, represents the same edit as $T$.

\subsection{Relative Scale and Geometric Equivalence}
\label{sec:equivalence}

Since monocular depth cannot determine the absolute scale of a scene, we assume that $\hat X$ approximately differs from $X$ by a similarity transformation and verify this in \cref{sec:exp_similarity}. $\hat X$ and $X$ differ by a similarity transformation $g$ if there exist a scale $s>0$, an orthogonal matrix $Q\in O(3)$, and a translation $\mathbf t$ such that $\hat X=g\circ X$, where $g(Y)=sQY+\mathbf t$. Let $X_i=X(\mathbf p_i)$ and $\hat X_i=\hat X(\mathbf p_i)$. They satisfy distance-ratio consistency if $\|\hat X_i-\hat X_j\|/\|\hat X_k-\hat X_l\|=\|X_i-X_j\|/\|X_k-X_l\|$ for any two non-degenerate segments.

\begin{proposition}[Distance-ratio consistency]
\label{prop:ratio}
For a point set that is not collinear, $\hat X$ and $X$ satisfy distance-ratio consistency if and only if they differ by a similarity transformation.
\end{proposition}

\begin{proposition}[Equivariance of the construction]
\label{prop:equivariance}
Let $\hat X=g\circ X$. For any control $\mathcal C$, $\mathrm{Ruler}(\mathcal C;\hat X)=g\big(\mathrm{Ruler}(\mathcal C;X)\big)$, \ie, $\hat T_0=g(T_0)$ and $\hat T_1=g(T_1)$. The translated points in the shifted scene satisfy $\hat X(\mathbf p)+\hat{\boldsymbol\delta}=g\big(X(\mathbf p)+\boldsymbol\delta\big)$, and the swept surface satisfies $\hat{\mathcal S}=g(\mathcal S)$ (\cref{sec:cues}). Consequently, the cues rendered from $\hat X$ with $\hat K$ are the same images as those rendered from $X$ with $K$.
\end{proposition}

\begin{proposition}[Stability of the construction]
\label{prop:stability}
Let $g$ be a similarity transformation with $\|\hat X(\mathbf p)-g(X(\mathbf p))\|\le\eta$ at the five control pixels, and let $d_{AB}=\|X(B)-X(A)\|>2\eta/s$. Then $\|\hat T_0-g(T_0)\|\le(1+2\alpha r+4\alpha L/d_{AB})\,\eta$, and the same holds for $\hat T_1$ with $\alpha$ replaced by $1-\alpha$.
\end{proposition}

By \cref{prop:ratio}, length ratios are invariants of a similarity transformation, so their errors are a necessary test of the assumption: a similarity transformation multiplies all lengths by $s$, and conversely, a correspondence preserving all pairwise distances is an isometry~\cite{dokmanic2015edm}. \Cref{prop:equivariance} holds because the construction uses only length ratios and unit directions: all lengths are multiplied by $s$, and directions are only rotated by $Q$. For the rendering, both maps lift each pixel along its camera ray, and the only similarity consistent with this scales the scene about the camera center~\cite{hartley2004multiple}; such a scaling changes neither the pixel a point projects to nor which point is closest, also for the displaced points off the surface. \Cref{prop:stability} shows how errors propagate: an error at the anchor $P$ passes to the endpoints directly, an error in the reference ruler is amplified by the length ratio $r$, and an error in the direction is amplified by the ruler length relative to $d_{AB}$, so $A$ and $B$ should be far apart. Proofs are given in the supplementary material. The ruler and cues built from monocular geometry thus represent the intended edit within this bound, without recovering the absolute scale. Likewise, independent reconstructions of the source and edited images are aligned by a similarity transformation on the shared static background (\cref{sec:benchmark}).

\subsection{Five-Point Ruler Construction}
\label{sec:five_point}

Picking the two endpoints of the target ruler directly is impractical: a direction on the image corresponds to infinitely many 3D directions, the ruler must align with the motion axis such as the slide rail of a drawer, the endpoint after editing often floats in mid-air (\eg, the pulled-out drawer front), and depth is unreliable near object boundaries. We instead pick five pixels on visible surfaces: $R_0$ and $R_1$ define the reference ruler, $P$ is the anchor that the target ruler passes through, and $A$ and $B$ are any two points on the motion axis that only determine the direction (left column of \cref{fig:single_ruler}). With the ratio $r$ and the anchor fraction $\alpha\in[0,1]$, the lifted points give the target ruler $\mathrm{Ruler}(\mathcal C;X)=(T_0,T_1)$:
\begin{equation}
\begin{gathered}
d=\|X(R_1)-X(R_0)\|,\quad L=rd,\\ \mathbf q=\frac{X(B)-X(A)}{\|X(B)-X(A)\|},\\
T_0=X(P)-\alpha L\mathbf q,\qquad T_1=X(P)+(1-\alpha)L\mathbf q .
\end{gathered}
\label{eq:ruler}
\end{equation}
We set $X=\hat X$ in both training and inference, which yields $\hat d$, $\hat{\mathbf q}$, $\hat L=r\hat d$, and $\hat T$. Since the anchor and the direction are specified separately, no control point needs to lie in mid-air or on an object boundary. For the drawer in \cref{fig:method}, $A$ and $B$ lie on the side panel of the upper drawer along the slide rail, and $P$ on the drawer front.

\subsection{Two Rendered Visual Cues}
\label{sec:cues}

\begin{figure}[t]
\centering
\includegraphics[width=\linewidth]{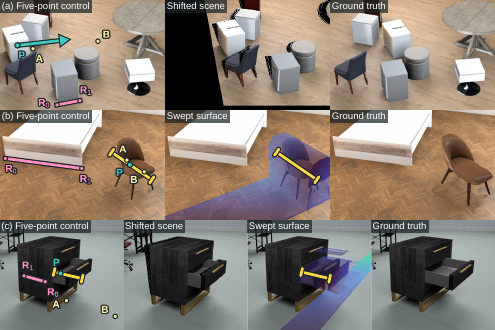}
\caption{One target ruler expresses different edits: (a) whole-object translation, (b) whole-object resizing, and (c) a drawer. Pink: reference ruler; teal arrow: displacement ruler; yellow bars: span rulers.}
\label{fig:single_ruler}
\end{figure}

The rendering operator $\Phi$ converts the target ruler into visual cues, $\Phi(\hat T;\hat X,I)\subseteq\{C_{\mathrm{move}},C_{\mathrm{resize}}\}$. The shifted scene $C_{\mathrm{move}}$ describes the motion, showing where the edited part should appear; the swept surface $C_{\mathrm{resize}}$ describes the final shape, marking the extent along $\hat{\mathbf q}$ that the part should occupy. Whole-object translation uses the former, whole-object resizing the latter, and edits beyond whole objects use both (\cref{fig:single_ruler}).

\paragraph{Shifted scene.}
Given the displacement $\hat{\boldsymbol\delta}=\hat T_1-\hat T_0$, we translate the 3D point of every valid pixel $\mathbf p\in\Omega$ by $\hat{\boldsymbol\delta}$, project it to $\mathbf p'=\pi_{\hat K}\big(\hat X(\mathbf p)+\hat{\boldsymbol\delta}\big)$ with the perspective projection $\pi_{\hat K}$, and bilinearly splat its color $I(\mathbf p)$ to the four pixels around $\mathbf p'$. Overlaps keep the point closest to the camera, and uncovered pixels stay black. $C_{\mathrm{move}}$ thus encodes the direction, length, and perspective scaling of the displacement (\cref{fig:single_ruler}(a)); the editing model applies it only to the object marked by the blue locator dot (\cref{sec:model}).

\paragraph{Swept surface.}
Let $M$ be the midpoint of $\hat T$ and $\tau(Y)=(Y-M)^\top\hat{\mathbf q}$. We keep the direction and length of the target ruler fixed, slide its midpoint over the bisecting plane $\{Y\mid\tau(Y)=0\}$, and keep every ruler that touches the scene point cloud $\mathcal X=\{\hat X(\mathbf p)\}_{\mathbf p\in\Omega}$. Such a ruler passes through $Y$ if and only if its midpoint is $Y-\tau(Y)\hat{\mathbf q}$ and $|\tau(Y)|<\hat L/2$, so the swept surface is
\begin{equation}
\hat{\mathcal S}=\bigcup_{\substack{Y\in\mathcal X\\ |\tau(Y)|<\hat L/2}}\Big\{Y-\tau(Y)\hat{\mathbf q}+t\,\hat{\mathbf q}\ \Big|\ t\in\big[-\tfrac{\hat L}2,\tfrac{\hat L}2\big]\Big\},
\label{eq:swept}
\end{equation}
We project every ruler in $\hat{\mathcal S}$ to a segment on the image, keep the one closest to the camera, color them by depth, overlay them semi-transparently on the source image, and mark the target ruler in bright yellow, which yields $C_{\mathrm{resize}}$ (\cref{fig:single_ruler}(b)), showing how long the target ruler appears at every depth.

\paragraph{Edits beyond whole objects.}
For pulling out a drawer (\cref{fig:single_ruler}(c)), the displacement ruler moves the drawer front from $\hat T_0$ to $\hat T_1$, and its shifted scene gives the final position of the front; the span ruler runs from the cabinet front to $\hat T_1$, and its swept surface gives the exposed length.

\subsection{Agent Constructs the Ruler}
\label{sec:agent}

Picking points manually requires 3D understanding, and many requests must first be measured and then calculated (\cref{fig:teaser}(c)). We therefore build an agent harness for ruler construction, in which a vision-language model calls tools to convert the request $y$ into the five-point control $\mathcal C$ and the edit instruction $c$.

\paragraph{Harness.}
The agent sees the source image $I$ and the geometry $\hat X$, picks points by pixel coordinates, measures the distance between two points or the projection of a segment onto an axis, and runs Python for calculation. The harness warns the agent of picked points near depth discontinuities, where depth is unreliable. Since the numbers are resolved in the geometry, the instruction $c$ written by the agent only describes the edited object, the action, and what must remain unchanged. Finally, the harness draws the picked points and the ruler on the source image, and the agent submits the ruler after previewing it (left of \cref{fig:method}).

\paragraph{Workflow.}
The agent decides by edit type which rulers to construct (\cref{sec:cues}) and then selects the control points following \cref{sec:five_point}. In \cref{fig:teaser}(c), it takes a section of the pole as both the reference ruler and the direction, measures the heights of the red and black clamps, computes the ratio of the required rise of the black clamp to the reference ruler, and anchors the ruler on the black clamp. Since the agent and manual annotation share the five-point representation, the user can drag the control points to refine the result.

\begin{table*}[t]
\centering
\caption{Comparison on 50 pairs sampled from the synthetic split. Geometric errors (mean\,/\,median\,/\,P90, px) count successful outputs only; full-image MSE$\times$1000\,/\,SSIM averages all outputs available. $\dagger$: ground truth. --: no success or unsupported.}
\label{tab:general}
\footnotesize\tabstyle
\fittab{\textwidth}{14}{l|l|cc|cc|c}{
\toprule
\multirow{2}{*}{Method} & \multirow{2}{*}{Input} & \multicolumn{2}{c|}{Translation} & \multicolumn{2}{c|}{Resizing} & Full image \\
\cmidrule(lr){3-7}
& & Success$\uparrow$ & Error (px)$\downarrow$ & Success$\uparrow$ & Error (px)$\downarrow$ & MSE$\downarrow$\,/\,SSIM$\uparrow$ \\
\midrule
\multirow{3}{*}{Qwen-Image-Edit-2511~\cite{wu2025qwenimage}} & 2D line & 0/31 (0\%) & -- & 0/19 (0\%) & -- & 6.97\,/\,0.881 \\
& Our 3D cues & 1/31 (3.2\%) & 15.15\,/\,15.15\,/\,15.15 & 0/19 (0\%) & -- & 15.54\,/\,0.830 \\
& Endpoint text & 0/31 (0\%) & -- & 1/19 (5.3\%) & 37.77\,/\,37.77\,/\,37.77 & 8.76\,/\,0.839 \\
\cmidrule{1-7}
\multirow{3}{*}{GPT-Image-2~\cite{openai2025gptimage}} & 2D line & 6/31 (19.4\%) & 17.76\,/\,15.19\,/\,25.21 & 13/19 (68.4\%) & 16.16\,/\,15.70\,/\,26.27 & 4.15\,/\,0.909 \\
& Our 3D cues & 3/31 (9.7\%) & 16.21\,/\,14.43\,/\,21.20 & 4/19 (21.1\%) & 17.32\,/\,16.79\,/\,31.05 & 5.91\,/\,0.897 \\
& Endpoint text & 16/31 (51.6\%) & 20.31\,/\,19.21\,/\,29.75 & 10/19 (52.6\%) & 18.71\,/\,14.62\,/\,40.50 & 3.55\,/\,0.906 \\
\cmidrule{1-7}
GSI-BAGEL~\cite{zhu2026gsibench} & Numeric text$^\dagger$ & 2/31 (6.5\%) & 64.40\,/\,64.40\,/\,68.47 & 1/19 (5.3\%) & 5.68\,/\,5.68\,/\,5.68 & 10.52\,/\,0.894 \\
\cmidrule{1-7}
\multirow{2}{*}{PhyEdit~\cite{xu2026phyedit}} & Mask + displ. & 11/31 (35.5\%) & 7.64\,/\,7.85\,/\,10.68 & -- & -- & 2.97\,/\,0.940 \\
& GT mask$^\dagger$ + displ. & 14/31 (45.2\%) & 7.73\,/\,7.05\,/\,11.77 & -- & -- & 2.71\,/\,0.942 \\
\cmidrule{1-7}
Thinking in Boxes~\cite{bhat2026thinkinginboxes} & 3D box & 21/31 (67.7\%) & 6.45\,/\,6.10\,/\,12.90 & 1/19 (5.3\%) & 12.80\,/\,12.80\,/\,12.80 & 6.20\,/\,0.885 \\
\cmidrule{1-7}
BoxCtrl~\cite{wang2026boxctrl} & 3D box & 25/31 (80.6\%) & \textbf{5.65}\,/\,3.14\,/\,14.51 & 14/19 (73.7\%) & 5.17\,/\,3.19\,/\,12.06 & 7.06\,/\,0.931 \\
\cmidrule{1-7}
RoPEMover~\cite{oztas2026ropemover} & Mask + displ. & 29/31 (93.5\%) & 7.13\,/\,6.94\,/\,11.92 & -- & -- & 2.74\,/\,0.916 \\
\midrule
\ours RulerEdit & Our 3D cues & \textbf{31/31 (100\%)} & 5.71\,/\,\textbf{3.09}\,/\,\textbf{7.90} & \textbf{19/19 (100\%)} & \textbf{4.65}\,/\,\textbf{2.71}\,/\,\textbf{10.98} & \textbf{0.64}\,/\,\textbf{0.963} \\
\bottomrule}
\end{table*}

\subsection{Editing Model: Learning to Follow Rulers from Blender}
\label{sec:model}

\paragraph{Conditioning.}
We build on Qwen-Image-Edit-2511~\cite{wu2025qwenimage}, an MM-DiT~\cite{esser2024sd3} model, with condition images $\mathcal K=\{I_\bullet\}\cup\Phi(\hat T;\hat X,I)$, where $I_\bullet$ is the source image with a blue locator dot on the object to edit. The condition images are fed with the text into Qwen2.5-VL~\cite{bai2025qwen25vl} to obtain semantic tokens and encoded by the VAE into latent tokens that preserve appearance; both enter the MM-DiT with the noisy latents (bottom of \cref{fig:method}). The frame-axis index of the 3D rotary positional embedding~\cite{su2024roformer} marks the image role: 0 for the generated image, 1 for the source image, 2 for the shifted scene, and 3 for the swept surface. A missing cue is omitted, so one model handles any combination of cues without new parameters. The text is a fixed prefix explaining the blue dot and the cues, followed by $c$ (see the supplementary material).

\paragraph{Training data.}
We procedurally generate before-and-after image pairs in Blender (right of \cref{fig:method}). Each sample randomly draws the room, furniture, materials, lighting, and camera, and applies the edit of a target ruler to one object or part. The 10,156 training pairs cover more than twenty mechanisms, including drawers, sliding doors, telescoping tubes, lifting desks, liquid levels, and roller blinds. As at inference, the cues are built from the depth and intrinsics that DA3~\cite{lin2025da3} predicts from the rendered source image, so the model learns to use possibly biased cues.

\paragraph{Training objective.}
We freeze the base model, insert LoRA~\cite{hu2022lora} of rank 16 into the MM-DiT, and train it with flow matching~\cite{lipman2023flow,liu2023rectified}. Let $z^\ast$ be the VAE latent of the ground-truth image $I^\ast$. Only the image to be generated is noised, $z_\sigma=(1-\sigma)z^\ast+\sigma\boldsymbol\epsilon$ with $\boldsymbol\epsilon\sim\mathcal N(\mathbf 0,\mathbf I)$ and $\sigma\sim\mathcal U[0.001,1)$, and the model predicts the velocity $v_\theta(z_\sigma,\sigma;\mathcal K,c)$ with target $\boldsymbol\epsilon-z^\ast$. Since the edited region is usually small, we normalize it and the background separately. Let the target box be the bounding box of the ground-truth mask after editing, expanded by 10\,px, $m_j\in[0,1]$ its overlap fraction with the latent cell of element $j$, and $e_j=\big(v_{\theta,j}-(\boldsymbol\epsilon-z^\ast)_j\big)^2$. The training loss is
\begin{equation}
\mathcal L(\theta)=\frac12\,\mathbb E_{\sigma,\boldsymbol\epsilon}\left[\frac{\sum_j m_j e_j}{\sum_j m_j}+\frac{\sum_j(1-m_j)\,e_j}{\sum_j(1-m_j)}\right].
\label{eq:loss}
\end{equation}

\section{RulerBench}
\label{sec:benchmark}

RulerBench contains two splits, and each pair provides the source image, the ground-truth target image, and target rulers. For each split, we design an automatic measurement that recovers the edit actually performed in the generated image. Feeding the ground-truth target image to the measurement in place of the generated image gives the error of the measurement, which is the smallest error it can resolve.

\paragraph{Synthetic split (RulerBench-Sim).}
The synthetic split contains 1,305 rigid whole-object edits rendered in Blender: 745 translations and 560 single-axis resizings. It is independent of the training data.

\paragraph{Evaluation on the synthetic split.}
We segment the edited object in the source and generated images with SAM~3~\cite{carion2026sam3} and reconstruct the two images separately with monocular depth. The two reconstructions differ only by a similarity transformation on the static background (\cref{sec:equivalence}), and we fit this transformation to bring both into the same coordinate frame. For translation, we register the point clouds of the object before and after the edit to obtain its actual displacement; for resizing, we read the actual span of the object along the ruler direction. We report the resulting deviation in pixels on $768\times512$ images and call it the geometric error: for translation, it is the distance between the projected actual and target positions of the anchor; for resizing, it is the difference between the projected lengths of the actual span and the target ruler. The measurement itself has a geometric error of 3.29\,/\,13.08\,px (median\,/\,P90).

\paragraph{Capture split (RulerBench-Capture).}
The capture split contains 105 captured pairs covering whole-object translations and edits beyond whole objects. We capture the images before and after each edit from a fixed viewpoint, and measure the length $d$ of the reference ruler and the length $\ell$ of the target ruler with a tape measure, which gives the ratio $r=\ell/d$. Each endpoint of the target ruler is manually annotated on the image in which it is visible and lifted to 3D, and the two images are aligned on the static background, which yields the ground-truth target ruler $T=(T_0,T_1)$.

\paragraph{Evaluation on the capture split.}
An agent picks corresponding points on the source and generated images with the tools of \cref{sec:agent}. We lift these points to 3D with monocular depth and align the two images on the static background as above, which gives the edit vector, \ie, the 3D displacement or span actually produced in the generated image. This measurement requires no segmentation and applies to all edit types. Let $\mathbf g=T_1-T_0$ be the ground-truth vector and $\mathbf v$ the evaluated vector, which is either the measured edit vector or an agent-constructed ruler. The 3D metrics are the length error $e_\ell=\big|\|\mathbf v\|-\|\mathbf g\|\big|/\|\mathbf g\|$ and the direction error $e_\theta=\angle(\mathbf v,\mathbf g)$. Placing both vectors at $T_0$ and projecting them onto the image with $\mathbf p_0=\pi(T_0)$, $\mathbf p_{\mathbf g}=\pi(T_1)$, and $\mathbf p_{\mathbf v}=\pi(T_0+\mathbf v)$, the image-space metrics are the projected length error and the endpoint error
\begin{equation}
\begin{gathered}
e_{\mathrm{proj}}=\big|\|\mathbf p_{\mathbf v}-\mathbf p_0\|-\|\mathbf p_{\mathbf g}-\mathbf p_0\|\big|,\\
e_{\mathrm{EPE}}=\|\mathbf p_{\mathbf v}-\mathbf p_{\mathbf g}\|.
\end{gathered}
\label{eq:epe}
\end{equation}
The measurement itself has $e_\ell$ of 1.50\%\,/\,4.84\%, $e_\theta$ of 1.37\textdegree\,/\,4.67\textdegree, and $e_{\mathrm{EPE}}$ of 2.95\,/\,9.87\,px (median\,/\,P90).

\begin{figure*}[t]
\centering
\includegraphics[width=\textwidth]{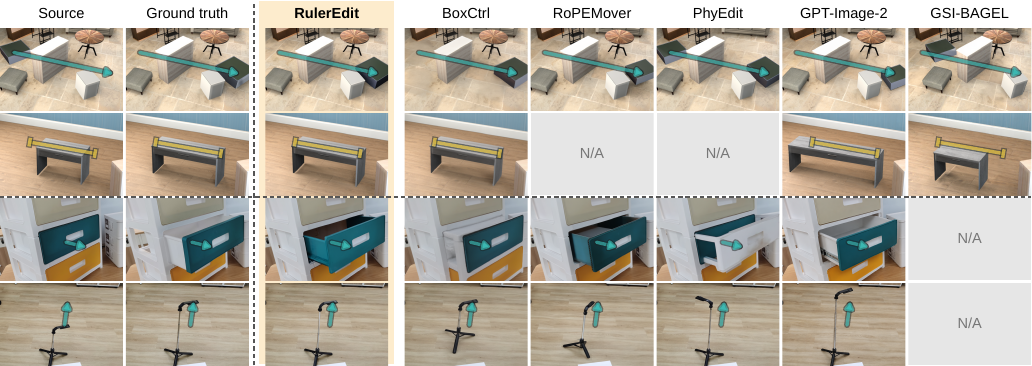}
\caption{Qualitative comparison. The top two rows are from the synthetic split and the bottom two from the capture split. The target ruler is overlaid on every image. GPT-Image-2 takes endpoint text; N/A: unsupported edit.}
\label{fig:comparison}
\end{figure*}
\section{Experiments}
\label{sec:experiments}

\subsection{Experimental Setup}
\label{sec:exp_setup}

The editing model is trained as described in \cref{sec:model} with AdamW at a learning rate of $5\times10^{-5}$, an effective batch size of 48, and 6,000 steps; further training and sampling settings are given in the supplementary material. Depth and intrinsics are predicted by DA3~\cite{lin2025da3} on synthetic and MoGe-3~\cite{kong2026moge3} on captured images. The ruler-construction and measurement agents use GPT-6-astra.

\subsection{Compared Methods}
\label{sec:exp_compared}

We convert the target ruler into the native control signal of each method. The edited object is segmented by SAM~3 from its name and the anchor $P$, and all 3D quantities use the same predicted depth and intrinsics as RulerEdit.

\paragraph{3D conditions.}
PhyEdit~\cite{xu2026phyedit} and RoPEMover~\cite{oztas2026ropemover} translate a masked region by a given displacement, so we apply them only to whole-object translations, drawers, and telescoping. PhyEdit takes the 3D displacement $T_1-T_0$, and RoPEMover takes the image-plane displacement and depth change derived from it. BoxCtrl~\cite{wang2026boxctrl} and Thinking in Boxes~\cite{bhat2026thinkinginboxes} take a source and a target 3D box. The source box is fitted to the point cloud inside the mask, and the target box is the source box translated along the target ruler or stretched along it to the target span.

\paragraph{Text conditions.}
Qwen-Image-Edit-2511~\cite{wu2025qwenimage} and GPT-Image-2~\cite{openai2025gptimage} receive the target ruler as a 2D line drawn on the source image, as our 3D cues, or as endpoint text, \ie, the endpoint coordinates $(u/767,\,v/511,\,(Z-Z_{\min})/(Z_{\max}-Z_{\min}))$ written into the instruction, where $[Z_{\min},Z_{\max}]$ is the depth range of the source image. GSI-BAGEL, \ie, BAGEL~\cite{deng2025bagel} fine-tuned on GSI-Bench~\cite{zhu2026gsibench}, receives the displacement or scaling factor as a number in the instruction, computed from the ground truth.

\subsection{Comparison with Other Editing Methods}
\label{sec:exp_general}

Since the outputs of many compared methods cannot be measured automatically, we randomly sample 50 pairs from the synthetic split, and GPT-6.1-sol judges every output against a single criterion: an output counts as successful if no visual cue remains, the object appears at the target position and, for translation, has left its original position, and the appearance of the object, the viewpoint, and the rest of the scene are preserved. We measure the geometric error on successful outputs and the full-image MSE and SSIM on all outputs (translations only for PhyEdit and RoPEMover).

RulerEdit succeeds on all 50 pairs, with a geometric error on par with or below the best compared method and the lowest full-image error (\cref{tab:general,fig:comparison}). Methods conditioned on masks or 3D boxes succeed on most translations, but only BoxCtrl resizes reliably. Untrained general-purpose models cannot interpret our 3D cues, and GPT-Image-2 follows endpoint text only partly, with larger errors.

\begin{table}[t]
\centering
\caption{Comparison on the capture split with the ground-truth ruler. Success is judged as in \cref{sec:exp_general}; errors (median\,/\,P90) count successful outputs only. RoPEMover and PhyEdit support 91 pairs; GPT-Image-2 takes endpoint text.}
\label{tab:capture_pixel}
\footnotesize\tabstyle
\fittab{\columnwidth}{16}{l|c|cc|cc|cc}{
\toprule
\multirow{2}{*}{Method} & \multirow{2}{*}{Succ.$\uparrow$} & \multicolumn{2}{c|}{$e_\ell$ (\%)$\downarrow$} & \multicolumn{2}{c|}{$e_\theta$ (\textdegree)$\downarrow$} & \multicolumn{2}{c}{$e_{\mathrm{EPE}}$ (px)$\downarrow$} \\
\cmidrule(lr){3-8}
& & Med. & P90 & Med. & P90 & Med. & P90 \\
\midrule
BoxCtrl~\cite{wang2026boxctrl} & 31/105 & 3.83 & 60.19 & 1.70 & 35.34 & 4.97 & 26.97 \\
RoPEMover~\cite{oztas2026ropemover} & 55/91 & 5.93 & 24.53 & 5.15 & 34.23 & 11.92 & 43.73 \\
PhyEdit~\cite{xu2026phyedit} & 47/91 & 6.13 & 36.73 & 2.81 & 10.65 & 10.74 & 31.89 \\
GPT-Image-2~\cite{openai2025gptimage} & 98/105 & 15.51 & 47.94 & 7.57 & 17.26 & 31.00 & 69.27 \\
\midrule
\ours RulerEdit & 93/105 & \textbf{2.41} & \textbf{23.07} & 2.45 & 10.89 & \textbf{4.05} & \textbf{16.96} \\
\bottomrule}
\end{table}

\subsection{Editing Error on the Capture Split}
\label{sec:exp_capture}

\Cref{tab:capture_pixel} compares the methods on the capture split, all given the ground-truth ruler and measured as in \cref{sec:benchmark}. RulerEdit has the lowest length and endpoint errors at both the median and P90. GPT-Image-2 succeeds slightly more often, but its endpoint error is several times larger: it produces plausible edits without following the specified size. RoPEMover, PhyEdit, and BoxCtrl fail more often, mostly on drawers and telescoping, which require understanding the part structure and synthesizing what is revealed as it slides out.

\begin{table}[t]
\centering
\caption{Ruler construction and editing on the capture split (mean\,/\,median\,/\,P90). Construction covers all 105 pairs; editing uses the ground-truth or the agent-constructed ruler and counts successful outputs only.}
\label{tab:capture}
\footnotesize\tabstyle
\fittab{\columnwidth}{8}{l|c|cc}{
\toprule
\multirow{2}{*}{Metric} & Construction & \multicolumn{2}{c}{Editing} \\
\cmidrule(lr){2-4}
& Agent ruler & GT ruler & Agent ruler \\
\midrule
$e_\ell$ (\%)$\downarrow$ & 4.61\,/\,3.14\,/\,9.83 & 7.37\,/\,2.41\,/\,23.07 & 8.48\,/\,5.11\,/\,19.87 \\
$e_\theta$ (\textdegree)$\downarrow$ & 3.25\,/\,1.95\,/\,8.46 & 4.71\,/\,2.45\,/\,10.89 & 4.65\,/\,2.51\,/\,10.77 \\
$e_{\mathrm{proj}}$ (px)$\downarrow$ & 4.42\,/\,3.14\,/\,10.39 & 4.97\,/\,2.71\,/\,13.46 & 6.98\,/\,5.20\,/\,15.05 \\
$e_{\mathrm{EPE}}$ (px)$\downarrow$ & 5.52\,/\,4.22\,/\,11.68 & 6.17\,/\,4.05\,/\,16.96 & 8.46\,/\,6.97\,/\,17.79 \\
\bottomrule}
\end{table}

\Cref{tab:capture} separates ruler construction from ruler following. In the first setting, the agent receives the source image, the request, the reference ruler $R_0R_1$, and the ground-truth ratio $r$, and the target ruler it constructs is compared with the ground-truth ruler.
The second setting edits with the ground-truth ruler, and the third edits with the agent-constructed ruler, both measured as in \cref{sec:benchmark}. With the ground-truth ruler, the editing error is of the same order as the measurement error, so the editing model follows the ruler accurately. End to end, the length error grows clearly while the direction error barely changes: the agent finds the motion axis reliably, and most of the construction error comes from the length ratios of monocular depth (\cref{tab:similarity}).

\subsection{Editing Error on the Synthetic Split}
\label{sec:exp_sim}

\begin{table}[t]
\centering
\caption{Pixel errors on the synthetic split (mean, MSE$\times$1000). In\,/\,Out: inside\,/\,outside the edit region. GPT-Image-2 takes endpoint text. Bold excludes the unedited source image.}
\label{tab:sim}
\footnotesize\tabstyle
\fittab{\columnwidth}{12}{l|l|cc|cc}{
\toprule
\multirow{2}{*}{Task} & \multirow{2}{*}{Method} & \multicolumn{2}{c|}{MSE$\downarrow$} & \multicolumn{2}{c}{SSIM$\uparrow$} \\
\cmidrule(lr){3-6}
& & In & Out & In & Out \\
\midrule
\multirow{7}{*}{Transl.} & Source (no edit) & 49.93 & 0.25 & 0.644 & 0.998 \\
& PhyEdit & 18.87 & 1.20 & 0.730 & 0.966 \\
& PhyEdit (GT mask) & 18.47 & 1.17 & 0.733 & 0.966 \\
& BoxCtrl & 17.25 & 8.21 & 0.758 & 0.939 \\
& RoPEMover & 16.14 & 1.01 & 0.717 & 0.944 \\
& GPT-Image-2 & 23.38 & 1.70 & 0.675 & 0.931 \\
\ours \cellcolor{white} & RulerEdit & \textbf{5.98} & \textbf{0.16} & \textbf{0.825} & \textbf{0.978} \\
\midrule
\multirow{4}{*}{Resize} & Source (no edit) & 20.88 & 0.03 & 0.743 & 0.999 \\
& BoxCtrl & 12.63 & 4.74 & 0.764 & 0.955 \\
& GPT-Image-2 & 22.00 & 0.80 & 0.657 & 0.939 \\
\ours \cellcolor{white} & RulerEdit & \textbf{5.18} & \textbf{0.09} & \textbf{0.841} & \textbf{0.978} \\
\bottomrule}
\end{table}

We run PhyEdit, BoxCtrl, RoPEMover, and GPT-Image-2 on all 1,305 pairs of the synthetic split and compute pixel errors against the ground-truth target image. The edit region is the union of the bounding boxes of the edited object in the source and target images, each expanded by 10\,px; errors inside it reflect the edit, including the background revealed at the original position, and errors outside it reflect background preservation. RulerEdit is the best on all four metrics for both tasks (\cref{tab:sim}), with well under half the in-box MSE of the next best method. Its geometric error is 9.34\,/\,3.49\,/\,13.39\,px for translation and 5.38\,/\,3.44\,/\,10.30\,px for resizing (mean\,/\,median\,/\,P90), and the medians are close to the measurement error, showing that RulerEdit produces accurate sizes.

\subsection{Stability of Length Ratios}
\label{sec:exp_similarity}

\begin{table}[t]
\centering
\caption{Errors of monocular geometry (median\,/\,P90). Sim(3): held-out residual after fitting a similarity transformation to the ground-truth point cloud, relative to the point-cloud radius.}
\label{tab:similarity}
\footnotesize\tabstyle
\fittab{\columnwidth}{12}{l|l|ccc|c}{
\toprule
\multirow{2}{*}{Data} & \multirow{2}{*}{Depth} & \multicolumn{3}{c|}{Error (\%)$\downarrow$} & Rel.\ ruler \\
\cmidrule(lr){3-5}
& & Abs. & Ratio & Sim(3) & $e_{\mathrm{EPE}}$ (px)$\downarrow$ \\
\midrule
\multirow{2}{*}{Blender} & DA3 & 25.70\,/\,33.70 & 0.83\,/\,2.87 & 1.41\,/\,3.31 & 2.26\,/\,10.76 \\
& MoGe-3 & 17.91\,/\,26.66 & 3.28\,/\,8.95 & 3.45\,/\,5.00 & 8.44\,/\,36.01 \\
\midrule
FreeRef-1 & MoGe-3 & 104.43\,/\,326.19 & 3.22\,/\,10.10 & -- & 2.15\,/\,6.02 \\
\midrule
\multirow{2}{*}{Capture} & DA3 & 11.04\,/\,25.47 & 3.91\,/\,12.63 & -- & 4.67\,/\,15.37 \\
& MoGe-3 & 7.90\,/\,26.05 & 2.90\,/\,10.82 & -- & 3.34\,/\,9.82 \\
\bottomrule}
\end{table}

This experiment verifies the assumption of \cref{sec:equivalence}. \Cref{tab:similarity} compares the errors of absolute lengths and length ratios on Blender scenes, FreeRef-1 calibration-board photographs~\cite{schiks2023freeref}, and the capture split, and reports $e_{\mathrm{EPE}}$ of a relative ruler built along the ground-truth direction with the ground-truth ratio. The length-ratio error is far below the absolute-length error on all data. On Blender scenes, a similarity transformation fits the predicted geometry closely, with a smaller residual for DA3. DA3 is more accurate on renderings and MoGe-3 is more accurate on photographs.

\begin{table}[t]
\centering
\caption{Form of the visual cue (FLUX.2-klein 4B, synthetic split). Median\,/\,P90; MSE$\times$1000.}
\label{tab:ablation_cue}
\footnotesize\tabstyle
\fittab{\columnwidth}{10}{l|l|c|cc}{
\toprule
\multirow{2}{*}{Task} & \multirow{2}{*}{Cue} & Geo.\ error & \multicolumn{2}{c}{MSE$\downarrow$} \\
\cmidrule(lr){3-5}
& & (px)$\downarrow$ & In & Out \\
\midrule
\multirow{3}{*}{Transl.} & Endpoint text & 117.54\,/\,330.78 & 41.25\,/\,84.97 & 2.02\,/\,6.62 \\
& 2D line & 6.47\,/\,16.75 & 18.71\,/\,37.18 & 0.47\,/\,1.08 \\
\ours \cellcolor{white} & Shifted scene & \textbf{4.36}\,/\,\textbf{14.10} & \textbf{13.57}\,/\,\textbf{33.45} & \textbf{0.35}\,/\,\textbf{0.99} \\
\midrule
\multirow{3}{*}{Resize} & Endpoint text & 38.07\,/\,135.58 & 24.83\,/\,50.21 & 0.45\,/\,1.58 \\
& 2D line & 9.38\,/\,26.20 & 10.25\,/\,25.99 & 0.30\,/\,0.47 \\
\ours \cellcolor{white} & Swept surface & \textbf{5.95}\,/\,\textbf{17.77} & \textbf{9.03}\,/\,\textbf{22.07} & \textbf{0.22}\,/\,\textbf{0.35} \\
\bottomrule}
\end{table}
\begin{table}[t]
\centering
\caption{Combining the two cues (228 validation edits beyond whole objects, mean, MSE$\times$1000, target box expanded by 8\,px).}
\label{tab:ablation_combo}
\footnotesize\tabstyle
\fittab{\columnwidth}{12}{l|l|cc|cc}{
\toprule
\multirow{2}{*}{Training} & \multirow{2}{*}{Input} & \multicolumn{2}{c|}{MSE$\downarrow$} & \multicolumn{2}{c}{SSIM$\uparrow$} \\
\cmidrule(lr){3-6}
& & In & Out & In & Out \\
\midrule
\multirow{3}{*}{Single cue} & Shifted scene & 5.82 & 0.62 & 0.820 & 0.980 \\
& Swept surface & 12.61 & 0.66 & 0.732 & 0.979 \\
& Both & 6.17 & 0.55 & 0.811 & 0.980 \\
\midrule
\multirow{3}{*}{Both cues} & Shifted scene & 5.93 & 0.40 & 0.819 & 0.982 \\
& Swept surface & 18.49 & 0.74 & 0.703 & 0.981 \\
\ours \cellcolor{white} & Both & \textbf{5.53} & \textbf{0.39} & \textbf{0.824} & \textbf{0.983} \\
\bottomrule}
\end{table}

\subsection{Ablation Studies}
\label{sec:exp_ablation}

\paragraph{Form of the visual cue.}
We train three FLUX.2-klein 4B~\cite{bfl2025flux2} models that receive the target ruler as our 3D cues, a 2D line, or endpoint text (\cref{sec:exp_compared}), with all other settings identical, and evaluate them as in \cref{sec:exp_sim}. The 3D cues give the lowest error on every metric (\cref{tab:ablation_cue}), and endpoint text gives errors much higher, showing that textual coordinates are harder to learn than the rendered cues.

\paragraph{Combining the two cues.}
We train two more FLUX.2-klein 4B models on the full training set. In one, the 1,707 pairs that use both cues keep them; in the other, each keeps only one cue. We evaluate both models on 228 validation edits beyond whole objects, given the shifted scene, the swept surface, or both (\cref{tab:ablation_combo}). Using both cues in training and inference performs best, whereas the model trained with single cues does not benefit from receiving both.

\section{Conclusion}
\label{sec:conclusion}

We present RulerEdit, which brings spatial intelligence into 2D image editing models and enables quantitative image editing. An agent constructs the rulers from requests for request-driven editing, and the model, trained only on Blender renderings, transfers to real photographs. RulerEdit relies on the relative scale of monocular depth, and a ruler describes only translation and extension along a straight line. It cannot express rotations such as opening a door or non-rigid deformations such as bending a hose, which we plan to explore in future work, moving image generation from semantic correctness toward physical correctness.

\clearpage
\section*{LLM Usage Statement}
We used Claude Code (Anthropic) to assist with refining author-prepared text, related work and citations, and figures. All AI-assisted content was reviewed by the authors. The authors take full responsibility for all submitted content, regardless of any LLM or AI-tool use.

{
    \small
    \bibliographystyle{ieeenat_fullname}
    \bibliography{main}

@String(CVPR= {IEEE Conf. Comput. Vis. Pattern Recog.})

@String(ICCV= {Int. Conf. Comput. Vis.})

@String(ECCV= {Eur. Conf. Comput. Vis.})

@String(NIPS= {Adv. Neural Inform. Process. Syst.})

@String(ACMMM= {ACM Int. Conf. Multimedia})

@String(ICLR = {Int. Conf. Learn. Represent.})

@String(CVPR  = {CVPR})

@String(ICCV  = {ICCV})

@String(ECCV  = {ECCV})

@String(NIPS  = {NeurIPS})

@String(ACMMM = {ACM MM})

@String(ICLR  = {ICLR})

@inproceedings{brooks2023instructpix2pix,
  author    = {Tim Brooks and Aleksander Holynski and Alexei A. Efros},
  title     = {{InstructPix2Pix}: Learning To Follow Image Editing Instructions},
  booktitle = CVPR,
  year      = {2023}
}

@article{wu2025qwenimage,
  author  = {Chenfei Wu and Jiahao Li and Jingren Zhou and Junyang Lin and Kaiyuan Gao and Kun Yan and Sheng-ming Yin and Shuai Bai and Xiao Xu and Yilei Chen and others},
  title   = {{Qwen-Image} Technical Report},
  journal = {arXiv preprint arXiv:2508.02324},
  year    = {2025}
}

@misc{google2025nanobanana,
  author       = {{Google}},
  title        = {{Gemini 2.5 Flash Image (Nano Banana)}},
  howpublished = {\url{https://deepmind.google/models/gemini/image/}},
  year         = {2025}
}

@misc{openai2025gptimage,
  author       = {{OpenAI}},
  title        = {{GPT Image}},
  howpublished = {\url{https://platform.openai.com/docs/guides/image-generation}},
  year         = {2025}
}

@inproceedings{xu2026phyedit,
  author    = {Ruihang Xu and Dewei Zhou and Xiaolong Shen and Fan Ma and Yi Yang},
  title     = {{PhyEdit}: Towards Real-World Object Manipulation via Physically-Grounded Image Editing},
  booktitle = ACMMM,
  year      = {2026}
}

@inproceedings{wang2025genspace,
  author    = {Zehan Wang and Jiayang Xu and Ziang Zhang and Tianyu Pang and Chao Du and Hengshuang Zhao and Zhou Zhao},
  title     = {{GenSpace}: Benchmarking Spatially-Aware Image Generation},
  booktitle = NIPS,
  year      = {2025}
}

@inproceedings{lin2025da3,
  author    = {Haotong Lin and Sili Chen and Jun Hao Liew and Donny Y. Chen and Zhenyu Li and Yang Zhao and Sida Peng and Hengkai Guo and Xiaowei Zhou and Guang Shi and Jiashi Feng and Bingyi Kang},
  title     = {{Depth Anything 3}: Recovering the Visual Space from Any Views},
  booktitle = ICLR,
  year      = {2026}
}

@inproceedings{kong2026moge3,
  author    = {Lingyu Kong and Ruicheng Li and Ruicheng Wang and Sicheng Xu and Chengtang Yao and Jianfeng Xiang and Jiaolong Yang},
  title     = {{MoGe-3}: Fine-Detail Monocular Geometry Estimation with Self-Guided Sparse Volumetric Refinement},
  booktitle = NIPS,
  year      = {2026}
}

@article{bai2025qwen25vl,
  author  = {Shuai Bai and Keqin Chen and Xuejing Liu and Jialin Wang and Wenbin Ge and Sibo Song and Kai Dang and Peng Wang and Shijie Wang and Jun Tang and others},
  title   = {{Qwen2.5-VL} Technical Report},
  journal = {arXiv preprint arXiv:2502.13923},
  year    = {2025}
}

@inproceedings{esser2024sd3,
  author    = {Patrick Esser and Sumith Kulal and Andreas Blattmann and Rahim Entezari and Jonas M{\"u}ller and Harry Saini and Yam Levi and Dominik Lorenz and Axel Sauer and Frederic Boesel and others},
  title     = {Scaling Rectified Flow Transformers for High-Resolution Image Synthesis},
  booktitle = {ICML},
  year      = {2024}
}

@article{su2024roformer,
  author  = {Jianlin Su and Murtadha Ahmed and Yu Lu and Shengfeng Pan and Wen Bo and Yunfeng Liu},
  title   = {{RoFormer}: Enhanced Transformer with {Rotary Position Embedding}},
  journal = {Neurocomputing},
  volume  = {568},
  pages   = {127063},
  year    = {2024}
}

@inproceedings{hu2022lora,
  author    = {Edward J. Hu and Yelong Shen and Phillip Wallis and Zeyuan Allen-Zhu and Yuanzhi Li and Shean Wang and Lu Wang and Weizhu Chen},
  title     = {{LoRA}: Low-Rank Adaptation of Large Language Models},
  booktitle = ICLR,
  year      = {2022}
}

@inproceedings{lipman2023flow,
  author    = {Yaron Lipman and Ricky T. Q. Chen and Heli Ben-Hamu and Maximilian Nickel and Matt Le},
  title     = {Flow Matching for Generative Modeling},
  booktitle = ICLR,
  year      = {2023}
}

@inproceedings{liu2023rectified,
  author    = {Xingchao Liu and Chengyue Gong and Qiang Liu},
  title     = {Flow Straight and Fast: Learning to Generate and Transfer Data with Rectified Flow},
  booktitle = ICLR,
  year      = {2023}
}

@misc{blender,
  author       = {{Blender Online Community}},
  title        = {Blender -- a {3D} Modelling and Rendering Package},
  organization = {Blender Foundation},
  howpublished = {\url{https://www.blender.org}}
}

@inproceedings{chen2024spatialvlm,
  author    = {Boyuan Chen and Zhuo Xu and Sean Kirmani and Brian Ichter and Dorsa Sadigh and Leonidas Guibas and Fei Xia},
  title     = {{SpatialVLM}: Endowing Vision-Language Models with Spatial Reasoning Capabilities},
  booktitle = CVPR,
  year      = {2024}
}

@inproceedings{michel2023object3dit,
  author    = {Oscar Michel and Anand Bhattad and Eli VanderBilt and Ranjay Krishna and Aniruddha Kembhavi and Tanmay Gupta},
  title     = {{OBJECT 3DIT}: Language-guided {3D}-aware Image Editing},
  booktitle = NIPS,
  year      = {2023}
}

@inproceedings{pan2023draggan,
  author    = {Xingang Pan and Ayush Tewari and Thomas Leimk{\"u}hler and Lingjie Liu and Abhimitra Meka and Christian Theobalt},
  title     = {{Drag Your GAN}: Interactive Point-based Manipulation on the Generative Image Manifold},
  booktitle = {ACM SIGGRAPH Conf. Proc.},
  year      = {2023}
}

@article{xiao2026spatialedit,
  author  = {Yicheng Xiao and Wenhu Zhang and Lin Song and Yukang Chen and Wenbo Li and Nan Jiang and Tianhe Ren and Haokun Lin and Wei Huang and Haoyang Huang and Xiu Li and Nan Duan and Xiaojuan Qi},
  title   = {{SpatialEdit}: Benchmarking Fine-Grained Image Spatial Editing},
  journal = {arXiv preprint arXiv:2604.04911},
  year    = {2026}
}

@inproceedings{cheng20253dfixup,
  author    = {Yen-Chi Cheng and Krishna Kumar Singh and Jae Shin Yoon and Alexander Schwing and Liang-Yan Gui and Matheus Gadelha and Paul Guerrero and Nanxuan Zhao},
  title     = {{3D-Fixup}: Advancing Photo Editing with {3D} Priors},
  booktitle = {ACM SIGGRAPH Conf. Proc.},
  year      = {2025}
}

@article{omran2025controllable3dplacement,
  author  = {Mohamed Omran and Dimitris Kalatzis and Jens Petersen and Amirhossein Habibian and Auke Wiggers},
  title   = {Controllable {3D} Placement of Objects with Scene-Aware Diffusion Models},
  journal = {arXiv preprint arXiv:2506.21446},
  year    = {2025}
}

@inproceedings{zhu2025freefine,
  author    = {Hanshen Zhu and Zhen Zhu and Kaile Zhang and Yiming Gong and Yuliang Liu and Xiang Bai},
  title     = {Training-free Geometric Image Editing on Diffusion Models},
  booktitle = ICCV,
  year      = {2025}
}

@inproceedings{koo2025flowdrag,
  author    = {Gwanhyeong Koo and Sunjae Yoon and Younghwan Lee and Ji Woo Hong and Chang D. Yoo},
  title     = {{FlowDrag}: {3D}-aware Drag-based Image Editing with Mesh-guided Deformation Vector Flow Fields},
  booktitle = {ICML},
  year      = {2025}
}

@inproceedings{li2026genscale,
  author    = {Lingxiao Li and Max Whitton and Ledell Wu and Boqing Gong},
  title     = {{GenScale}: A Benchmark for Relative Object Scale in Image Generation and Editing},
  booktitle = NIPS,
  year      = {2026}
}

@inproceedings{shi2024lightningdrag,
  author    = {Yujun Shi and Jun Hao Liew and Hanshu Yan and Vincent Tan and Jiashi Feng},
  title     = {{LightningDrag}: Lightning Fast and Accurate Drag-based Image Editing Emerging from Videos},
  booktitle = {ICML},
  year      = {2025}
}

@inproceedings{pu2025geodrag,
  author    = {Xinyu Pu and Hongsong Wang and Jie Gui and Pan Zhou},
  title     = {{Dragging with Geometry}: From Pixels to Geometry-Guided Image Editing},
  booktitle = ICLR,
  year      = {2026}
}

@inproceedings{yu2025objectmover,
  author    = {Xin Yu and Tianyu Wang and Soo Ye Kim and Paul Guerrero and Xi Chen and Qing Liu and Zhe Lin and Xiaojuan Qi},
  title     = {{ObjectMover}: Generative Object Movement with Video Prior},
  booktitle = CVPR,
  year      = {2025}
}

@inproceedings{cho2026spatialclaw,
  author    = {Seokju Cho and Ryo Hachiuma and Abhishek Badki and Hang Su and Byung-Kwan Lee and Chan Hee Song and Sifei Liu and Subhashree Radhakrishnan and Seungryong Kim and Yu-Chiang Frank Wang and Min-Hung Chen},
  title     = {{SpatialClaw}: Rethinking Action Interface for Agentic Spatial Reasoning},
  booktitle = NIPS,
  year      = {2026}
}

@inproceedings{oztas2026ropemover,
  author    = {Ipek Oztas and Duygu Ceylan and Aybars Bugra Aksoy and Aysegul Dundar},
  title     = {{RoPEMover}: Depth-Aware Object Relocation via Positional Embeddings},
  booktitle = NIPS,
  year      = {2026}
}

@article{wu2026reconspatial,
  author  = {Junfei Wu and Qiuyue Wang and Xuhong Huang and Qihang Peng and Mingsheng Li and Jian Guan and Qiang Liu and Shu Wu and Liang Wang and Shuai Bai and Tieniu Tan},
  title   = {{Reconstruction as Spatial Evaluation}: Diagnosing Cross-View Spatial Intelligence in Large Vision-Language Models},
  journal = {arXiv preprint arXiv:2611.02026},
  year    = {2026}
}

@inproceedings{shin2024instantdrag,
  author    = {Joonghyuk Shin and Daehyeon Choi and Jaesik Park},
  title     = {{InstantDrag}: Improving Interactivity in Drag-based Image Editing},
  booktitle = {ACM SIGGRAPH Asia Conf. Proc.},
  year      = {2024}
}

@inproceedings{ling2024freedrag,
  author    = {Pengyang Ling and Lin Chen and Pan Zhang and Huaian Chen and Yi Jin and Jinjin Zheng},
  title     = {{FreeDrag}: Feature Dragging for Reliable Point-based Image Editing},
  booktitle = CVPR,
  year      = {2024}
}

@inproceedings{cheng2024spatialrgpt,
  author    = {An-Chieh Cheng and Hongxu Yin and Yang Fu and Qiushan Guo and Ruihan Yang and Jan Kautz and Xiaolong Wang and Sifei Liu},
  title     = {{SpatialRGPT}: Grounded Spatial Reasoning in Vision-Language Models},
  booktitle = NIPS,
  year      = {2024}
}

@inproceedings{bhat2026thinkinginboxes,
  author    = {Pradhaan S Bhat and Naveen Chandra R and Rishubh Parihar and Vaibhav Vavilala and R. Venkatesh Babu and D. A. Forsyth and Anand Bhattad},
  title     = {{Thinking in Boxes}: {3D} Editing in Real Images Made Easy},
  booktitle = NIPS,
  year      = {2026}
}

@inproceedings{li2024puppetmaster,
  author    = {Ruining Li and Chuanxia Zheng and Christian Rupprecht and Andrea Vedaldi},
  title     = {{Puppet-Master}: Scaling Interactive Video Generation as a Motion Prior for Part-Level Dynamics},
  booktitle = ICCV,
  year      = {2025}
}

@inproceedings{pandey2024diffusionhandles,
  author    = {Karran Pandey and Paul Guerrero and Matheus Gadelha and Yannick Hold-Geoffroy and Karan Singh and Niloy J. Mitra},
  title     = {{Diffusion Handles} Enabling {3D} Edits for Diffusion Models by Lifting Activations to {3D}},
  booktitle = CVPR,
  year      = {2024}
}

@inproceedings{zhu2026gsibench,
  author    = {Muzhi Zhu and Shunyao Jiang and Huanyi Zheng and Zekai Luo and Hao Zhong and Anzhou Li and Kaijun Wang and Jintao Rong and Yang Liu and Hao Chen and Tao Lin and Chunhua Shen},
  title     = {Exploring Spatial Intelligence from a Generative Perspective},
  booktitle = CVPR,
  year      = {2026}
}

@inproceedings{xie2026objectmorpher,
  author    = {Yuhuan Xie and Aoxuan Pan and Yi-Hua Huang and Chirui Chang and Peng Dai and Xin Yu and Xiaojuan Qi},
  title     = {{ObjectMorpher}: {3D}-Aware Image Editing via Deformable {3DGS}},
  booktitle = CVPR,
  year      = {2026}
}

@inproceedings{zhang2025gooddrag,
  author    = {Zewei Zhang and Huan Liu and Jun Chen and Xiangyu Xu},
  title     = {{GoodDrag}: Towards Good Practices for Drag Editing with Diffusion Models},
  booktitle = ICLR,
  year      = {2025}
}

@inproceedings{wu2024neuralassets,
  author    = {Ziyi Wu and Yulia Rubanova and Rishabh Kabra and Drew A. Hudson and Igor Gilitschenski and Yusuf Aytar and Sjoerd van Steenkiste and Kelsey R. Allen and Thomas Kipf},
  title     = {{Neural Assets}: {3D}-Aware Multi-Object Scene Synthesis with Image Diffusion Models},
  booktitle = NIPS,
  year      = {2024}
}

@inproceedings{lu2024regiondrag,
  author    = {Jingyi Lu and Xinghui Li and Kai Han},
  title     = {{RegionDrag}: Fast Region-Based Image Editing with Diffusion Models},
  booktitle = ECCV,
  year      = {2024}
}

@inproceedings{li2024dragapart,
  author    = {Ruining Li and Chuanxia Zheng and Christian Rupprecht and Andrea Vedaldi},
  title     = {{DragAPart}: Learning a Part-Level Motion Prior for Articulated Objects},
  booktitle = ECCV,
  year      = {2024}
}

@inproceedings{wang2026boxctrl,
  author    = {Feifei Wang and Shiyuan Yang and Xiaoyu Li and Jing Liao},
  title     = {{BoxCtrl}: {3D}-Aware Visual Prompting for Geometric Image Editing},
  booktitle = {ACM SIGGRAPH Conf. Proc.},
  year      = {2026}
}

@article{zhang2026think3d,
  author  = {Zaibin Zhang and Yuhan Wu and Lianjie Jia and Yifan Wang and Zhongbo Zhang and Yijiang Li and Binghao Ran and Fuxi Zhang and Zhuohan Sun and Yizhuang Peng and Zhenfei Yin and Lijun Wang and Huchuan Lu},
  title   = {{Think3D}: Thinking with Space for Spatial Reasoning},
  journal = {arXiv preprint arXiv:2601.13029},
  year    = {2026}
}

@inproceedings{mou2024dragondiffusion,
  author    = {Chong Mou and Xintao Wang and Jiechong Song and Ying Shan and Jian Zhang},
  title     = {{DragonDiffusion}: Enabling Drag-style Manipulation on Diffusion Models},
  booktitle = ICLR,
  year      = {2024}
}

@inproceedings{shi2024dragdiffusion,
  author    = {Yujun Shi and Chuhui Xue and Jun Hao Liew and Jiachun Pan and Hanshu Yan and Wenqing Zhang and Vincent Y. F. Tan and Song Bai},
  title     = {{DragDiffusion}: Harnessing Diffusion Models for Interactive Point-based Image Editing},
  booktitle = CVPR,
  year      = {2024}
}

@inproceedings{yenphraphai2024imagesculpting,
  author    = {Jiraphon Yenphraphai and Xichen Pan and Sainan Liu and Daniele Panozzo and Saining Xie},
  title     = {{Image Sculpting}: Precise Object Editing with {3D} Geometry Control},
  booktitle = CVPR,
  year      = {2024}
}

@inproceedings{sajnani2024geodiffuser,
  author    = {Rahul Sajnani and Jeroen Vanbaar and Jie Min and Kapil D. Katyal and Srinath Sridhar},
  title     = {{GeoDiffuser}: Geometry-Based Image Editing with Diffusion Models},
  booktitle = {WACV},
  year      = {2025}
}

@inproceedings{he2026geoedit,
  author    = {Yi He and Jiangming Wang and Xinyu Wang and Mark Fong and Songchun Zhang and Yuxuan Xue and Hai-Tao Zheng and Yue Ma},
  title     = {{GeoEdit}: Geometry-Aware Object Editing via Dual-Branch Denoising},
  booktitle = ECCV,
  year      = {2026}
}

@inproceedings{ruan2026ctrlshift,
  author    = {Penghui Ruan and Bojia Zi and Xianbiao Qi and Youze Huang and Rong Xiao and Pichao Wang and Jiannong Cao and Yuhui Shi},
  title     = {{CTRL\&SHIFT}: High-quality Geometry-Aware Object Manipulation in Visual Generation},
  booktitle = ICLR,
  year      = {2026}
}

@inproceedings{luo2026pyspatial,
  author    = {Zhanpeng Luo and Ce Zhang and Silong Yong and Cunxi Dai and Qianwei Wang and Haoxi Ran and Guanya Shi and Katia Sycara and Yaqi Xie},
  title     = {{pySpatial}: Generating {3D} Visual Programs for Zero-Shot Spatial Reasoning},
  booktitle = ICLR,
  year      = {2026}
}

@article{gong2026sagent2,
  author  = {Rui Gong and Ruoyu Wang and Yalun Dai and Hao Li and Sidi Yang and Qihao Zhao and Hongyu Li and Zeyang Guan and Fangzhou Hong and Zhaoxi Chen and Kim-Hui Yap and Ziwei Liu},
  title   = {{S-Agent 2.0}: Spatial Reasoning with a General Coding Agent},
  journal = {arXiv preprint arXiv:2610.28354},
  year    = {2026}
}

@inproceedings{fang2024padiffusion,
  author    = {Zhou Fang and Yong-Lu Li and Lixin Yang and Cewu Lu},
  title     = {General Articulated Objects Manipulation in Real Images via Part-Aware Diffusion Process},
  booktitle = NIPS,
  year      = {2024}
}

@article{dokmanic2015edm,
  author  = {Ivan Dokmani{\'c} and Reza Parhizkar and Juri Ranieri and Martin Vetterli},
  title   = {Euclidean Distance Matrices: Essential Theory, Algorithms, and Applications},
  journal = {IEEE Signal Process. Mag.},
  volume  = {32},
  number  = {6},
  pages   = {12--30},
  year    = {2015}
}

@inproceedings{carion2026sam3,
  author    = {Nicolas Carion and Laura Gustafson and Yuan-Ting Hu and Shoubhik Debnath and Ronghang Hu and Didac Suris Coll-Vinent and Chaitanya Ryali and Kalyan Vasudev Alwala and Haitham Khedr and Andrew Huang and others},
  title     = {{SAM 3}: Segment Anything with Concepts},
  booktitle = ICLR,
  year      = {2026}
}

@article{deng2025bagel,
  author  = {Chaorui Deng and Deyao Zhu and Kunchang Li and Chenhui Gou and Feng Li and Zeyu Wang and Shu Zhong and Weihao Yu and Xiaonan Nie and Ziang Song and Guang Shi and Haoqi Fan},
  title   = {Emerging Properties in Unified Multimodal Pretraining},
  journal = {arXiv preprint arXiv:2505.14683},
  year    = {2025}
}

@article{schiks2023freeref,
  author  = {Luuk A. H. Schiks and Maura Cook and Laurentius R. Lipman and Arjan P. van Dijke and Kim Hutchinson and Paul van den Hoven and Arjo J. Loeve},
  title   = {Contactless Size Reference in Forensic Photography---Design and Verification of the Novel {FreeRef-1} System},
  journal = {Sensors},
  volume  = {23},
  number  = {8},
  pages   = {3790},
  year    = {2023}
}

@misc{bfl2025flux2,
  author = {{Black Forest Labs}},
  title  = {{FLUX.2}: Frontier Visual Intelligence},
  howpublished = {\url{https://bfl.ai/blog/flux-2}},
  year   = {2025}
}

@misc{menon2026robocurve,
  title        = {{GPT-6 Astra} on Robotic Manipulation},
  author       = {Menon, Achu and Machcha, Sravanthi and Zou, Sabrina and Chan, Tzu Kit and Chooi, Jay},
  year         = {2026},
  howpublished = {\url{https://openai.robocurve.org/gpt-6-astra/}}
}

@article{jia2026agentaspolicy,
  title   = {Agent as Policy for Robotic Manipulation},
  author  = {Jia, Mengzhao and Lin, Yang and Zhang, Xixin and Zhang, Zhihan and Liu, Xiaobai and Jiang, Meng},
  journal = {arXiv preprint arXiv:2609.12541},
  year    = {2026}
}

@article{zhou2026gptgear,
  title   = {Large Multimodal Models for Direct Robot Control: {GPT-6} as a Beginning},
  author  = {Zhou, Youwei and Hou, Bohan and Fu, Yankai and Lyu, Yaoxu and Ye, Yifan and Shan, Shilin and Guo, Chen and Liu, Jiaming and He, Ran and Shan, Caifeng and Zhang, Shanghang and Yang, Jianfei and Lu, Zhihe},
  journal = {arXiv preprint arXiv:2610.28259},
  year    = {2026}
}

@book{hartley2004multiple,
  title     = {Multiple View Geometry in Computer Vision},
  author    = {Hartley, Richard and Zisserman, Andrew},
  edition   = {2},
  publisher = {Cambridge University Press},
  year      = {2004}
}

@inproceedings{ho2022classifier,
  author    = {Jonathan Ho and Tim Salimans},
  title     = {Classifier-Free Diffusion Guidance},
  booktitle = {NeurIPS Workshop on Deep Generative Models and Downstream Applications},
  year      = {2021}
}

@inproceedings{loshchilov2019adamw,
  author    = {Ilya Loshchilov and Frank Hutter},
  title     = {Decoupled Weight Decay Regularization},
  booktitle = ICLR,
  year      = {2019}
}

@article{lowe2004sift,
  author  = {David G. Lowe},
  title   = {Distinctive Image Features from Scale-Invariant Keypoints},
  journal = {International Journal of Computer Vision},
  volume  = {60},
  number  = {2},
  pages   = {91--110},
  year    = {2004}
}

@article{fischler1981ransac,
  author  = {Martin A. Fischler and Robert C. Bolles},
  title   = {Random Sample Consensus: A Paradigm for Model Fitting with Applications to Image Analysis and Automated Cartography},
  journal = {Communications of the ACM},
  volume  = {24},
  number  = {6},
  pages   = {381--395},
  year    = {1981}
}

@incollection{turkowski1990resampling,
  author    = {Ken Turkowski},
  title     = {Filters for Common Resampling Tasks},
  booktitle = {Graphics Gems},
  editor    = {Andrew S. Glassner},
  publisher = {Academic Press},
  pages     = {147--165},
  year      = {1990}
}

@misc{mikhailov2019turbo,
  author       = {Anton Mikhailov},
  title        = {{Turbo}, An Improved Rainbow Colormap for Visualization},
  howpublished = {Google Research Blog},
  year         = {2019}
}
}

\clearpage
\setcounter{page}{1}
\setcounter{section}{0}
\setcounter{figure}{0}
\setcounter{table}{0}
\renewcommand{\thesection}{S\arabic{section}}
\renewcommand{\thefigure}{S\arabic{figure}}
\renewcommand{\thetable}{S\arabic{table}}
\renewcommand{\theHsection}{S\arabic{section}}
\renewcommand{\theHfigure}{S\arabic{figure}}
\renewcommand{\theHtable}{S\arabic{table}}
\newtheorem{lemma}{Lemma}[section]
\newcommand{\fittabx}[4]{\begingroup\setlength{\tabcolsep}{0pt}\sbox{\fitbox}{\begin{tabular}{#3}#4\end{tabular}}\setlength{\tabcolsep}{\dimexpr(#1-\wd\fitbox)/#2\relax}\sbox{\fitbox}{\begin{tabular}{#3}#4\end{tabular}}\setlength{\tabcolsep}{\dimexpr\tabcolsep+(#1-\wd\fitbox)/#2\relax}\sbox{\fitbox}{\begin{tabular}{#3}#4\end{tabular}}\setlength{\tabcolsep}{\dimexpr\tabcolsep+(#1-\wd\fitbox)/#2\relax}\begin{tabular}{#3}#4\end{tabular}\endgroup}

\maketitlesupplementary

\begin{strip}
\centering
\includegraphics[width=\linewidth]{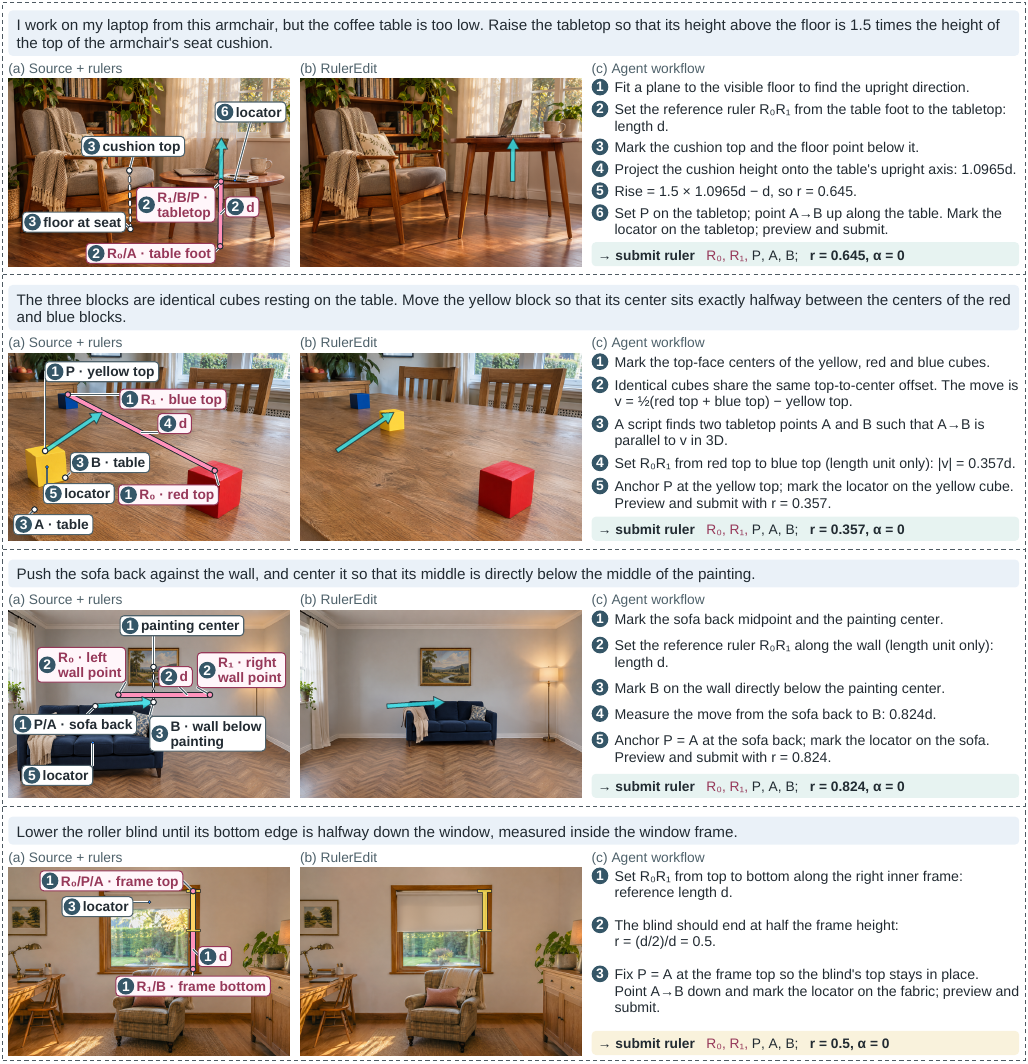}
\captionsetup{hypcap=false}
\vspace{-4pt}
\captionof{figure}{Examples of the ruler-construction agent, each with the editing request on top. (a) Source image with the points and segments selected by the agent and the target ruler. (b) Image generated by RulerEdit with the submitted control, overlaid with the same target ruler. (c) Working process of the agent; the step numbers correspond to the points selected in (a), and the last line gives the submitted ruler. ``locator'' labels the blue locator dot in the input of the editing model, which marks the object to edit and is not part of the ruler.}
\captionsetup{hypcap=true}
\label{fig:supp_agent}
\end{strip}

\section{Ruler-Construction Agent}
\label{sec:supp_agent}

\Cref{fig:supp_agent} shows the agent of \cref{sec:agent} on four everyday requests. The agent uses GPT-6-astra as in \cref{sec:exp_setup}. The user gives the intended edit only in text, so the agent first measures a reference length in the scene and then computes the target ruler. The agent is a tool for constructing the ruler, and the accuracy of the edit depends on the capability of the agent. In practice, the user can inspect the preview of the ruler and the steps of the agent and correct the picked points before editing.

\section{Proofs of Geometric Equivalence}
\label{sec:supp_proofs}

We follow the notation of \cref{sec:equivalence}. For a pixel $\mathbf p_i$, let $X_i=X(\mathbf p_i)$ and $\hat X_i=\hat X(\mathbf p_i)$ be its true and predicted 3D points, $d_{ij}=\|X_i-X_j\|$, and $\hat d_{ij}=\|\hat X_i-\hat X_j\|$. A similarity transformation is written as $g(Y)=sQY+\mathbf t$ with $s>0$ and $Q\in O(3)$, \ie, $Q^\top Q=I$. We assume that the points in a set are pairwise distinct, so that the segment between any two of them is non-degenerate. \Cref{sec:supp_prop1,sec:supp_prop2,sec:supp_render,sec:supp_align} treat the ideal case in which the predicted geometry is exactly a similarity transformation of the true one; \cref{sec:supp_prop3} bounds the error when this holds only approximately, and \cref{sec:supp_verify} measures it.

\subsection{Proof of \texorpdfstring{\cref{prop:ratio}}{Proposition 1}}
\label{sec:supp_prop1}

\paragraph{Sufficiency.}
If $\hat X_i=sQX_i+\mathbf t$, then $\hat X_i-\hat X_j=sQ(X_i-X_j)$. Since $Q$ preserves the Euclidean norm, $\hat d_{ij}=s\,d_{ij}$ for all $i,j$, and hence $\hat d_{ij}/\hat d_{kl}=d_{ij}/d_{kl}$.

\paragraph{Necessity.}
Suppose that distance-ratio consistency holds. Fix a pair $(k,l)$ and let $s=\hat d_{kl}/d_{kl}>0$. For any $(i,j)$, $\hat d_{ij}/\hat d_{kl}=d_{ij}/d_{kl}$ gives $\hat d_{ij}=s\,d_{ij}$, so all pairwise distances are scaled by the same factor. Let $Y_i=s^{-1}\hat X_i$. The sets $\{Y_i\}$ and $\{X_i\}$ then have identical pairwise distances. Point sets with identical pairwise distances differ by an isometry, a classical result of distance geometry~\cite{dokmanic2015edm}; we include a short proof for completeness.

Pick a base point, denoted $X_0$ and $Y_0$, and let $\mathbf x_i=X_i-X_0$ and $\mathbf y_i=Y_i-Y_0$. By the polarization identity,
\begin{equation*}
\begin{aligned}
\mathbf x_i^\top\mathbf x_j&=\tfrac12\big(\|\mathbf x_i\|^2+\|\mathbf x_j\|^2\\
&\qquad-\|\mathbf x_i-\mathbf x_j\|^2\big)\\
&=\tfrac12\big(d_{i0}^2+d_{j0}^2-d_{ij}^2\big).
\end{aligned}
\end{equation*}
The right-hand side depends only on pairwise distances, so $\mathbf x_i^\top\mathbf x_j=\mathbf y_i^\top\mathbf y_j$ for all $i,j$, and the two sets of vectors share the same Gram matrix $G$. On the subspace $V$ spanned by $\{\mathbf x_i\}$, we define the linear map $\phi\big(\sum_i c_i\mathbf x_i\big)=\sum_i c_i\mathbf y_i$. This map is well defined: if $\sum_i c_i\mathbf x_i=\sum_i c'_i\mathbf x_i$ and $\mathbf e=\mathbf c-\mathbf c'$, then
\begin{equation*}
\Big\|\sum_i e_i\mathbf y_i\Big\|^2=\mathbf e^\top G\,\mathbf e=\Big\|\sum_i e_i\mathbf x_i\Big\|^2=0 .
\end{equation*}
The same computation shows that $\phi$ preserves inner products, so $\phi$ is a linear isometry from $V$ onto $\phi(V)$ and $\dim\phi(V)=\dim V$. Mapping an orthonormal basis of the orthogonal complement of $V$ in $\mathbb R^3$ to an orthonormal basis of the orthogonal complement of $\phi(V)$ extends $\phi$ to an orthogonal transformation $Q\in O(3)$ with $\mathbf y_i=Q\mathbf x_i$. Therefore, with $\mathbf t=\hat X_0-sQX_0$,
\begin{equation*}
\hat X_i=sY_i=sQ(X_i-X_0)+sY_0=sQX_i+\mathbf t .
\end{equation*}

The derivation holds for any set with at least two distinct points. If the set is not collinear, $\dim V\ge2$; if it is not coplanar, $\dim V=3$, and $Q$ is then uniquely determined by $\phi$, and so is $g$. Since distances determine $Q$ only as an orthogonal matrix, $Q$ may contain a reflection, which is why \cref{sec:equivalence} takes $Q\in O(3)$ rather than $SO(3)$. The proof of \cref{prop:equivariance} uses only $Q^\top Q=I$ and therefore also holds for reflections.

\subsection{Proof of \texorpdfstring{\cref{prop:equivariance}}{Proposition 2}}
\label{sec:supp_prop2}

Suppose that $\hat X=g\circ X$ holds on all valid pixels and that the control $\mathcal C=(R_0,R_1,P,A,B;\,r,\alpha)$ is the same in both geometries. For brevity, we write $R_0$ for $X(R_0)$ and similarly for the other control points, so that $\hat X(R_0)=g(R_0)$. Let $(T_0,T_1)=\mathrm{Ruler}(\mathcal C;X)$ and $(\hat T_0,\hat T_1)=\mathrm{Ruler}(\mathcal C;\hat X)$.

\paragraph{Target ruler.}
The reference length is $\hat d=\|g(R_1)-g(R_0)\|=\|sQ(R_1-R_0)\|=s\,d$, and the direction is
\begin{equation*}
\hat{\mathbf q}=\frac{g(B)-g(A)}{\|g(B)-g(A)\|}=\frac{sQ(B-A)}{s\|B-A\|}=Q\mathbf q .
\end{equation*}
The ruler length is $\hat L=r\hat d=sL$, so
\begin{equation*}
\begin{aligned}
\hat T_0&=g(P)-\alpha\hat L\hat{\mathbf q}=sQP+\mathbf t-sQ(\alpha L\mathbf q)\\
&=g(P-\alpha L\mathbf q)=g(T_0).
\end{aligned}
\end{equation*}
Likewise, $\hat T_1=g(P)+(1-\alpha)\hat L\hat{\mathbf q}=g(T_1)$, \ie, $\mathrm{Ruler}(\mathcal C;g\circ X)=g\big(\mathrm{Ruler}(\mathcal C;X)\big)$.

\paragraph{Shifted scene.}
The displacement is $\hat{\boldsymbol\delta}=\hat T_1-\hat T_0=g(T_1)-g(T_0)=sQ\boldsymbol\delta$. For any point $Y$,
\begin{equation*}
g(Y)+\hat{\boldsymbol\delta}=sQY+\mathbf t+sQ\boldsymbol\delta=g(Y+\boldsymbol\delta).
\end{equation*}
The translated position of every source point in the predicted geometry is thus the image under $g$ of its translated position in the true geometry.

\paragraph{Swept surface.}
Let $M$ and $\tau$ be the midpoint and the signed distance of \cref{sec:cues} in the true geometry, and $\hat M$ and $\hat\tau$ those in the predicted geometry. Since $g$ is affine, $\hat M=\tfrac12(\hat T_0+\hat T_1)=g(M)$. For any point $Y$,
\begin{equation*}
\begin{aligned}
\hat\tau(g(Y))&=\big(g(Y)-g(M)\big)^\top\hat{\mathbf q}=\big(sQ(Y-M)\big)^\top Q\mathbf q\\
&=s\,(Y-M)^\top Q^\top Q\,\mathbf q=s\,\tau(Y).
\end{aligned}
\end{equation*}
Since $\hat L=sL$, the condition $|\hat\tau(g(Y))|<\hat L/2$ is equivalent to $|\tau(Y)|<L/2$, so both geometries select the same source pixels. For each selected point, the ruler through it in the predicted geometry consists of the points $g(Y)-\hat\tau\,\hat{\mathbf q}+t'\hat{\mathbf q}$ with $t'\in[-\hat L/2,\hat L/2]$. Substituting $t'=st$ with $t\in[-L/2,L/2]$ gives
\begin{equation*}
\begin{aligned}
&g(Y)-s\tau(Y)Q\mathbf q+st\,Q\mathbf q\\
&\quad=sQ\big(Y-\tau(Y)\mathbf q+t\mathbf q\big)+\mathbf t=g\big(Y-\tau(Y)\mathbf q+t\mathbf q\big)
\end{aligned}
\end{equation*}
so every ruler in the predicted geometry is the image of the corresponding ruler in the true geometry. Since the valid pixels are the same, $\hat{\mathcal X}=g(\mathcal X)$, and taking the union over the selected points gives $\hat{\mathcal S}=g(\mathcal S)$.

\subsection{Identical Rendering}
\label{sec:supp_render}

This section proves the last statement of \cref{prop:equivariance}: the two cues, each rendered with its own camera, are identical images. By definition, $X(\mathbf p)=Z(\mathbf p)K^{-1}\tilde{\mathbf p}$ and $\hat X(\mathbf p)=\hat Z(\mathbf p)\hat K^{-1}\tilde{\mathbf p}$, where $\tilde{\mathbf p}=[u,v,1]^\top$, the depths satisfy $Z,\hat Z>0$, and the intrinsic matrices $K$ and $\hat K$ are upper triangular with positive diagonal entries and a bottom-right entry of 1.

\begin{lemma}
\label{lem:scaling}
Suppose that $\hat X=g\circ X$ holds on all valid pixels $\Omega$, and that the scene points $\{X(\mathbf p)\}_{\mathbf p\in\Omega}$ lie neither on a twisted cubic nor on the union of a plane and a line through the camera center. Then $\mathbf t=\mathbf 0$, $Q=I$, and $\hat K=K$, \ie, $\hat X(\mathbf p)=s\,X(\mathbf p)$ and $\hat Z=s\,Z$.
\end{lemma}

\begin{proof}
For every $\mathbf p\in\Omega$,
\begin{equation*}
\pi_{\hat K}\big(g(X(\mathbf p))\big)=\pi_{\hat K}\big(\hat X(\mathbf p)\big)=\mathbf p=\pi_K\big(X(\mathbf p)\big).
\end{equation*}
The map $Y\mapsto\pi_{\hat K}(g(Y))$ is a pinhole camera with projection matrix $\hat K[\,sQ\mid\mathbf t\,]$, and $\pi_K$ has projection matrix $K[\,I\mid\mathbf 0\,]$. The two cameras give the same image for all scene points. By the uniqueness of camera resectioning~\cite{hartley2004multiple}, under the non-degeneracy condition of the lemma, these correspondences determine the projection matrix up to a nonzero factor, so $\hat K[\,sQ\mid\mathbf t\,]=\lambda K[\,I\mid\mathbf 0\,]$ for some $\lambda\neq0$. Comparing the last columns gives $\hat K\mathbf t=\mathbf 0$, and $\mathbf t=\mathbf 0$ since $\hat K$ is invertible. Comparing the left $3\times3$ blocks gives $Q=(\lambda/s)\hat K^{-1}K$. The right-hand side is upper triangular with diagonal entries $(\lambda/s)f_x/\hat f_x$, $(\lambda/s)f_y/\hat f_y$, and $\lambda/s$, which share the same sign. A matrix that is both orthogonal and upper triangular is diagonal with entries $\pm1$, so $Q=\pm I$. If $Q=-I$, then $\hat X=-sX$ and the predicted depth is negative, which contradicts $\hat Z>0$. Hence $Q=I$ and $\hat K=(\lambda/s)K$, and comparing the bottom-right entries gives $\lambda=s$ and $\hat K=K$.
\end{proof}

\paragraph{Identical images.}
Under the assumption of \cref{lem:scaling}, every 3D point $Y$, not necessarily on an object surface, satisfies $\pi_{\hat K}(g(Y))=\pi_K(sY)=\pi_K(Y)$, and its depth is multiplied by $s$. In the shifted scene, every translated source point thus projects to the same position in both geometries and is splatted to the same pixels; since all depths are multiplied by $s$, each pixel keeps the same nearest point, whose color comes from the same pixel of the source image. In the swept surface, every ruler projects to the same segment and each pixel keeps the same nearest ruler; the depth range used for coloring is also multiplied by $s$, so the colors are unchanged, and the same holds for the mark of the target ruler. The two cues are therefore identical pixel by pixel.

The lemma shows that, when both maps lift pixels along camera rays, an exact similarity transformation reduces to a global scaling that leaves the camera unchanged and excludes reflections. \Cref{sec:equivalence} still writes $g$ as a general similarity transformation, since both the predicted geometry and the two independent reconstructions aligned in \cref{sec:benchmark} satisfy the assumption only approximately, and the closest similarity transformation need not be a pure scaling. The lemma also requires accurate intrinsics: an error in the intrinsics distorts the geometry anisotropically and breaks the similarity assumption, which the residual in \cref{sec:exp_similarity} measures.

\subsection{Proof of \texorpdfstring{\cref{prop:stability}}{Proposition 3}}
\label{sec:supp_prop3}

Let $g(Y)=sQY+\mathbf t$ be any similarity transformation such that $\|\hat X(\mathbf p)-g(X(\mathbf p))\|\le\eta$ at the five control pixels. We write $\hat R_0=\hat X(R_0)$ and denote the ideal position by $R_0'=g(X(R_0))$ and the error by $\mathbf e_{R_0}=\hat R_0-R_0'$, and similarly for the other four points; each error has a norm of at most $\eta$. By \cref{sec:supp_prop2}, the ideal positions give the reference length $d'=sd$, the direction $\mathbf q'=Q\mathbf q$, and the ruler length $L'=sL$, and $g(T_0)=P'-\alpha L'\mathbf q'$.

\paragraph{Reference length.}
By the triangle inequality,
\begin{equation*}
|\hat d-d'|=\big|\|\hat R_1-\hat R_0\|-\|R_1'-R_0'\|\big|\le\|\mathbf e_{R_1}-\mathbf e_{R_0}\|\le2\eta,
\end{equation*}
so $|\hat L-L'|=r\,|\hat d-d'|\le2r\eta$.

\paragraph{Direction.}
Let $\mathbf a=\hat B-\hat A$ and $\mathbf b=B'-A'$. Then $\|\mathbf b\|=s\,d_{AB}$ and $\|\mathbf a-\mathbf b\|\le2\eta<\|\mathbf b\|$, so $\mathbf a\neq\mathbf 0$. For nonzero vectors,
\begin{equation*}
\frac{\mathbf a}{\|\mathbf a\|}-\frac{\mathbf b}{\|\mathbf b\|}=\frac{\mathbf a-\mathbf b}{\|\mathbf b\|}+\mathbf a\Big(\frac1{\|\mathbf a\|}-\frac1{\|\mathbf b\|}\Big),
\end{equation*}
where the second term has the norm $\big|\|\mathbf b\|-\|\mathbf a\|\big|/\|\mathbf b\|\le\|\mathbf a-\mathbf b\|/\|\mathbf b\|$. Hence
\begin{equation*}
\|\hat{\mathbf q}-\mathbf q'\|\le\frac{2\|\mathbf a-\mathbf b\|}{\|\mathbf b\|}\le\frac{4\eta}{s\,d_{AB}} .
\end{equation*}

\paragraph{Endpoints.}
From $\hat T_0=\hat P-\alpha\hat L\hat{\mathbf q}$,
\begin{equation*}
\hat T_0-g(T_0)=\mathbf e_P-\alpha\big[(\hat L-L')\hat{\mathbf q}+L'(\hat{\mathbf q}-\mathbf q')\big].
\end{equation*}
With $\|\hat{\mathbf q}\|=1$ and $L'=sL$,
\begin{equation*}
\begin{aligned}
\|\hat T_0-g(T_0)\|&\le\eta+\alpha\Big(2r\eta+sL\cdot\frac{4\eta}{s\,d_{AB}}\Big)\\
&=\Big(1+2\alpha r+\frac{4\alpha L}{d_{AB}}\Big)\eta .
\end{aligned}
\end{equation*}
The same derivation for $\hat T_1=\hat P+(1-\alpha)\hat L\hat{\mathbf q}$ replaces $\alpha$ by $1-\alpha$ in the coefficient. \qed

The ratio $L/d_{AB}$ in the bound is a length ratio of the true geometry and does not depend on the scale; dividing both sides by $L'=sL$ gives the endpoint error relative to the ruler length. The bound depends only on the deviations at the five control points, so only the geometry near these points needs to be close to a similarity transformation. The harness warns the agent of points near depth discontinuities (\cref{sec:agent}) precisely to reduce $\eta$ at these points.

\subsection{Alignment of Two Reconstructions}
\label{sec:supp_align}

RulerBench measures an edit by reconstructing the source and generated images separately and aligning them on the static background (\cref{sec:benchmark}). Let the two reconstructions be $g\circ X$ and $g'\circ X'$, where the similarity transformations $g$ and $g'$ generally differ. Since the generated image keeps the viewpoint, the background has the same true geometry in both images, and there the two reconstructions differ by $h=g'\circ g^{-1}$, which is again a similarity transformation. Fitting $h$ on the background and applying $h^{-1}$ to the reconstruction of the generated image expresses both images through the same $g$. The measured edit is then the true edit transformed by $g$, so its length relative to the reference length is unchanged. The error of this measurement in practice is reported in \cref{sec:benchmark}.

\subsection{Experimental Verification}
\label{sec:supp_verify}

\Cref{sec:exp_similarity} tests the similarity assumption in \cref{tab:similarity}. This section gives the protocol of \cref{tab:similarity} and tests \cref{prop:stability,prop:equivariance} on 200 Blender scenes. All ground-truth points are taken from pixels with reliable depth away from depth boundaries.

\begin{figure}[t]
\centering
\includegraphics[width=\linewidth]{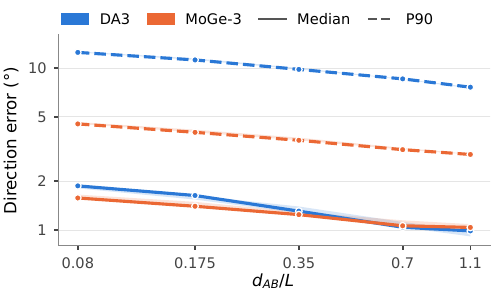}
\caption{Direction error versus the spacing of $A$ and $B$ ($\alpha=0.5$). Solid lines: median; dashed lines: P90; shading: range over $r\in\{0.5,1,2\}$.}
\label{fig:supp_spacing}
\end{figure}

\paragraph{Protocol of \texorpdfstring{\cref{tab:similarity}}{Table 5}.}
On Blender scenes, we randomly sample 1,024 pairs of segments per image, each with a 3D length of at least 0.25\,m. On the FreeRef-1 photographs~\cite{schiks2023freeref}, we use line segments of known length on the calibration board. The capture split uses the reference ruler, the target ruler, and the tape-measure readings annotated for each pair. Let $d$ and $\hat d$ be the true and predicted lengths of a segment. (1)~Abs.\ treats the predicted unit as meters and measures $|\hat d/d-1|$. (2)~Ratio is the relative error of the length ratio of a pair of segments: with $f=(\hat d_1/\hat d_2)/(d_1/d_2)$, the error is $|f-1|$; on Blender and FreeRef-1, where the two segments play symmetric roles, we use the order-independent $\max(f,1/f)-1$, which agrees with $|f-1|$ to first order. (3)~Sim(3) fits a similarity transformation from the ground truth to the prediction on part of the points of each image and divides the root-mean-square residual on the remaining points by the point-cloud radius. (4)~Rel.\ ruler takes one segment of a pair as the reference ruler and places, along the direction of the other segment in the predicted geometry, a ruler whose length is the true length ratio times the predicted reference length; its error is the pixel distance between the projected and true endpoints.

\paragraph{Verification of the bound in \texorpdfstring{\cref{prop:stability}}{Proposition 3}.}
With the geometry predicted by DA3~\cite{lin2025da3} and MoGe-3~\cite{kong2026moge3}, we randomly sample 2,048 five-point controls per image, with $r$ log-uniform on $[0.25,4]$ and $\alpha\in\{0,0.5,1\}$. For each image, we fit a similarity transformation $g$ to all valid points and take the maximum residual at the five control points as $\eta$. Fewer than 1\% of the controls violate the premise $d_{AB}>2\eta/s$ because $A$ and $B$ are too close, and the endpoint errors of all other controls stay within the bound (\cref{tab:supp_bound}). At $\alpha=0$, the endpoint is the anchor and the bound $\eta$ is attained; for $\alpha>0$, the bound adds up all terms in the worst case, and the actual error is far below it.

\begin{table}[t]
\centering
\caption{Verification of the bound in \cref{prop:stability} (endpoint $T_0$, all controls satisfying the premise). Error\,/\,bound is the ratio of $\|\hat T_0-g(T_0)\|$ to the bound, so a maximum of at most 1 means that every control satisfies \cref{prop:stability}. The relative error is $\|\hat T_0-g(T_0)\|/(sL)$.}
\label{tab:supp_bound}
\footnotesize\tabstyle
\fittabx{\columnwidth}{12}{l|c|cc|cc}{
\toprule
\multirow{2}{*}{Depth} & \multirow{2}{*}{$\alpha$} & \multicolumn{2}{c|}{Error\,/\,bound} & \multicolumn{2}{c}{Relative error (\%)} \\
\cmidrule(lr){3-4}\cmidrule(l){5-6}
& & Med. & Max & Med. & P90 \\
\midrule
\multirow{3}{*}{DA3} & 0 & 0.63 & 1.00 & 0.77 & 4.13 \\
& 0.5 & 0.18 & 0.82 & 1.11 & 4.75 \\
& 1 & 0.15 & 0.74 & 1.60 & 5.77 \\
\midrule
\multirow{3}{*}{MoGe-3} & 0 & 0.66 & 1.00 & 2.49 & 12.15 \\
& 0.5 & 0.19 & 0.81 & 3.31 & 12.57 \\
& 1 & 0.15 & 0.72 & 4.84 & 13.78 \\
\bottomrule}
\end{table}

\paragraph{Error and the spacing of $A$ and $B$.}
\Cref{prop:stability} suggests placing $A$ and $B$ far apart. We place $A$ and $B$ on a fixed 3D line on a visible plane, keep their midpoint and the other control points fixed, and vary only their spacing. For both depth models, the direction error decreases as the spacing increases (\cref{fig:supp_spacing}).

\paragraph{Accuracy of the visual cues.}
By \cref{prop:equivariance}, the two cues are identical when the two geometries differ by a similarity transformation, which monocular geometry does not satisfy exactly. We sample 16 five-point controls per image and compare the cues obtained from the geometry predicted by DA3 with those obtained from the true geometry (\cref{tab:supp_cue}). For the shifted scene, we compare the translated position of every source pixel, also relative to the projected length of the target ruler; for the swept surface, we compare the selected source pixels by IoU and the projected endpoints of the rulers.

\begin{table}[t]
\centering
\caption{Differences between the visual cues obtained from the predicted geometry (DA3) and from the true geometry. Errors: median\,/\,P90; IoU: median\,/\,P10.}
\label{tab:supp_cue}
\footnotesize\tabstyle
\fittabx{\columnwidth}{8}{cc|cc}{
\toprule
\multicolumn{2}{c|}{Shifted scene} & \multicolumn{2}{c}{Swept surface} \\
\cmidrule(r){1-2}\cmidrule(l){3-4}
Position (px)$\downarrow$ & Relative (\%)$\downarrow$ & IoU (\%)$\uparrow$ & Endpoint (px)$\downarrow$ \\
\midrule
2.24\,/\,15.74 & 1.01\,/\,5.35 & 94.84\,/\,86.39 & 3.74\,/\,20.17 \\
\bottomrule}
\end{table}

\begin{figure*}[t]
\centering
\includegraphics[width=\textwidth]{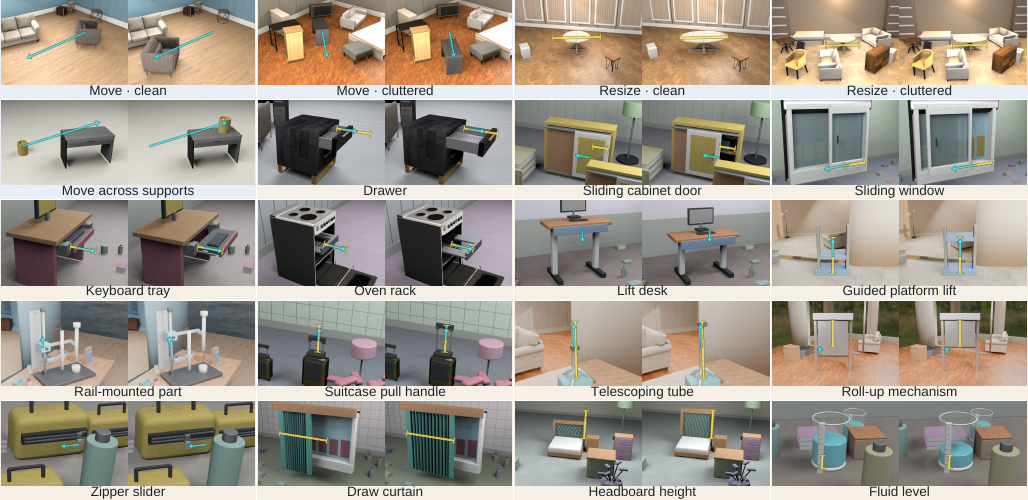}
\caption{Typical examples from the training set. Each pair shows the source image (left) and the target image (right), both overlaid with the target ruler. Teal arrows: displacement rulers; yellow bars: span rulers.}
\label{fig:supp_train}
\end{figure*}

\section{Training and Inference of the Editing Model}
\label{sec:supp_model}

\paragraph{Rendering of the visual cues.}
All condition images are generated from the source image at $768\times512$. The swept surface is colored by depth with the Turbo colormap~\cite{mikhailov2019turbo} and overlaid on the source image with an opacity of 50\%, and 95\% at its edges. The target ruler is a bright yellow double-headed arrow with a dark outline, and the locator dot is a blue dot on a dark background.

\paragraph{Text input.}
All samples share the following prefix:
\begin{quote}
\small
The blue dot in the original image marks the object to be edited. The MOVE reference image shows the reference positions of all valid pixels from the original image after the specified 3D translation. The RESIZE reference image provides a yellow ruler as a guide, and the colored swept surfaces provide spatial references left by sweeping this ruler through the scene. Follow the user's instructions: change only what the user asks to change, and keep everything else unchanged. Do not retain the blue dot, ruler, or sweep markings in the output. The user's instruction is as follows:
\end{quote}
The edit instruction for a whole-object edit is short, such as ``Move the bed.'' For edits beyond whole objects, it states which parts move and which stay fixed, such as ``Move only the movable jaw assembly of the parallel clamp. \ldots{} Do not move the long clamp bar, the fixed jaw at the other end, or its pressure pad.''

\paragraph{Optimization.}
LoRA~\cite{hu2022lora} is inserted into the query, key, value, and output projections of both the image and text streams in every attention layer, with a scaling factor of 16. We use AdamW~\cite{loshchilov2019adamw} with $\beta_1=0.9$ and $\beta_2=0.999$, a weight decay of $10^{-4}$, and gradient clipping at 1. Training runs on six NVIDIA L20 GPUs with an effective batch size of 48. The learning rate warms up linearly over 100 steps to $5\times10^{-5}$, stays constant until step 4,000, and follows a cosine decay to $5\times10^{-6}$ at step 6,000; training takes about 91 hours. Our model uses the checkpoint at step 6,000.

\paragraph{Inference.}
We sample with 40 Euler steps of the flow-matching ODE~\cite{lipman2023flow}, a classifier-free guidance~\cite{ho2022classifier} scale of 4, and an empty negative prompt, and keep the norm rescaling of the guided prediction in Qwen-Image~\cite{wu2025qwenimage}.

\begin{figure*}[t]
\centering
\includegraphics[width=\textwidth]{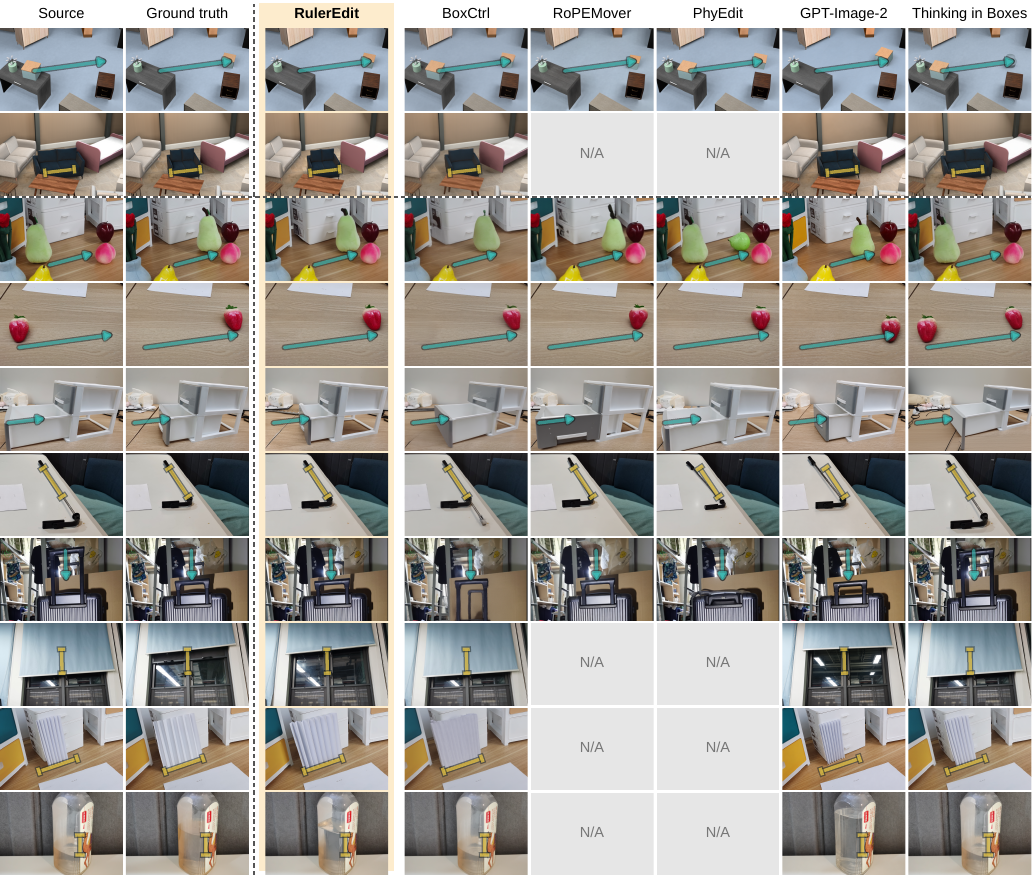}
\caption{More qualitative comparisons. The top two rows are from the synthetic split and the bottom eight from the capture split. The target ruler is overlaid on every image. GPT-Image-2 takes endpoint text; N/A: unsupported edit.}
\label{fig:supp_qual}
\end{figure*}

\section{Training Data and RulerBench}
\label{sec:supp_data}

\paragraph{Training data.}
We render the training data in Blender with randomly sampled scenes, lighting, viewpoints, materials, and textures. \Cref{fig:supp_train} shows typical examples. Whole-object edits include translations and single-axis resizings in clean and cluttered scenes, as well as translations across supporting surfaces. Edits beyond whole objects cover mechanisms such as drawers, sliding doors, telescoping, lifting desks, liquid levels, and roller blinds.

\paragraph{RulerBench-Sim.}
The synthetic split contains 1,305 whole-object edits rendered in Blender, independent of the training set. The 50 pairs of \cref{sec:exp_general} are drawn from these pairs, sorted by task ID, with \texttt{random.Random(42).sample} in Python.

\paragraph{Ground-truth rulers of RulerBench-Capture.}
The two endpoints of the target ruler are annotated on the photographs in which they are visible and must be brought into the camera frame of the source image. Since the tripod and the background may shift slightly between the two shots, we match SIFT~\cite{lowe2004sift} features on the static background, align the pixels by the median translation $\Delta\mathbf u$ of the RANSAC~\cite{fischler1981ransac} inliers, and unify the scale by the median ratio $\rho$ of the two depth maps on the background. Endpoints $\mathbf e$ and $\mathbf e'$ annotated on the source and target images are lifted to
\begin{equation*}
\begin{aligned}
X(\mathbf e)&=z_0(\mathbf e)\,\hat K_0^{-1}[\mathbf e,1]^\top,\\
X(\mathbf e')&=\rho\,z_1(\mathbf e')\,\hat K_0^{-1}[\mathbf e'+\Delta\mathbf u,1]^\top,
\end{aligned}
\end{equation*}
where $z_0$ and $z_1$ are the depths of the source and target images and $\hat K_0$ is the intrinsics of the source image, all predicted by MoGe-3~\cite{kong2026moge3}.

\section{Settings of the Compared Methods}
\label{sec:supp_baselines}

This section supplements \cref{sec:exp_compared}. Open-source methods use the official code and released weights. All methods generate at their native resolutions, and the outputs are resized to $768\times512$ with Lanczos interpolation~\cite{turkowski1990resampling} for evaluation.

\paragraph{3D conditions.}
Among the instances that SAM~3~\cite{carion2026sam3} returns, we take the highest-scoring one that scores above 0.5 and covers $P$. PhyEdit~\cite{xu2026phyedit} takes the displacement as normalized coordinates on three axes following its interface. RoPEMover~\cite{oztas2026ropemover} takes the image-plane displacement and depth change of the median point of the point cloud inside the mask. For BoxCtrl~\cite{wang2026boxctrl} and Thinking in Boxes~\cite{bhat2026thinkinginboxes}, we fit the ground plane to the background points with RANSAC, determine the orientation of the source box by PCA constrained to the ground plane, and take the 1st to 99th percentiles of the point coordinates as its extent along each axis. For resizing, one axis of the box is aligned with the direction of the target ruler, and its extent along this axis is mapped to the two ends of the ruler.

\paragraph{Text conditions.}
Qwen-Image-Edit-2511~\cite{wu2025qwenimage} uses the original weights, and GPT-Image-2~\cite{openai2025gptimage} is called through its API; both use the same prompts. With the 2D line or our 3D cues, the model takes the source image with the locator dot and a second image, either the source image with the 2D line or our visual cue. With endpoint text, the prompt explains that a translation moves the anchor on the object from $T_0$ to $T_1$ and that, for a resizing, $T_0$ and $T_1$ are the two ends of the edited object along the ruler. For GSI-BAGEL, we use the weights released with GSI-Bench~\cite{zhu2026gsibench}, built on BAGEL~\cite{deng2025bagel}, and write a translation as displacements in centimeters along the right, down, and forward directions of the camera, and a resizing as a scaling factor along one axis.

\section{Success Judgment}
\label{sec:supp_judge}

For each output, GPT-6.1-sol views the source image, the ground-truth target image, and the editing request, and records a success label with a one-sentence reason.

On the synthetic split, the judge applies the criterion of \cref{sec:exp_general} and checks the positions in crops around the ground-truth source and target positions. Leaving the original position means that the source crop matches the ground truth, so an output that copies the object and keeps the original fails. For resizing, appearing at the target position also requires the span along the given axis to roughly match the target ruler.

The capture split contains part edits, so the position criterion of \cref{sec:exp_general} becomes whether the correct object or part is edited in the requested direction. The judge receives the following instruction:
\begin{quote}\small
No visual hints remain: blue dots, ruler lines, swept surfaces, or transport fields. Only hints added relative to the original image count as residue. The output must perform the requested operation on the correct object or part and in the correct direction. Clear no-ops, reversals, and wrong-part edits fail. Use the original image to assess preservation and the real target to interpret the operation and its plausible visual effects. Newly revealed content need not match the target. No numerical error threshold or pixel equality is required. Preserve object identity, appearance, 3D pose apart from the requested change, camera view, and unrelated content. Allow natural changes in shape, occlusion, reflection, and perspective caused by the edit, as well as minor texture differences. Perspective effects are not changes to 3D shape or orientation. Use success only if all three criteria pass, and fail otherwise.
\end{quote}

\section{More on End-to-End Ruler Construction and Editing}
\label{sec:supp_e2e}

In \cref{tab:capture}, the agent constructing the ruler receives the reference ruler $R_0R_1$ and the ground-truth ratio $r$. \Cref{tab:supp_e2e} adds a setting that provides neither: the agent receives only the source image and the editing request containing a text description of the reference ruler.

\begin{table}[t]
\centering
\caption{Errors of the agent-constructed ruler on the capture split (mean\,/\,median\,/\,P90). w/ and w/o: with and without the reference ruler $R_0R_1$ and the ratio $r$. Construction covers all 105 pairs; editing counts successful outputs only.}
\label{tab:supp_e2e}
\scriptsize\tabstyle
\fittabx{\columnwidth}{10}{l|cc|cc}{
\toprule
\multirow{2}{*}{Metric} & \multicolumn{2}{c|}{Construction} & \multicolumn{2}{c}{Editing} \\
\cmidrule(lr){2-3}\cmidrule(l){4-5}
& w/ & w/o & w/ & w/o \\
\midrule
$e_\ell$ (\%) & 4.61\,/\,3.14\,/\,9.83 & 4.53\,/\,2.53\,/\,9.27 & 8.48\,/\,5.11\,/\,19.87 & 8.08\,/\,4.35\,/\,19.19 \\
$e_\theta$ (\textdegree) & 3.25\,/\,1.95\,/\,8.46 & 3.51\,/\,2.18\,/\,8.20 & 4.65\,/\,2.51\,/\,10.77 & 5.75\,/\,3.45\,/\,12.66 \\
$e_{\mathrm{proj}}$ (px) & 4.42\,/\,3.14\,/\,10.39 & 4.81\,/\,3.32\,/\,9.59 & 6.98\,/\,5.20\,/\,15.05 & 7.54\,/\,5.64\,/\,19.08 \\
$e_{\mathrm{EPE}}$ (px) & 5.52\,/\,4.22\,/\,11.68 & 6.05\,/\,4.74\,/\,12.02 & 8.46\,/\,6.97\,/\,17.79 & 9.04\,/\,6.67\,/\,20.73 \\
\bottomrule}
\end{table}

Without the reference ruler, the direction and endpoint errors rise slightly. Under the judgment of \cref{sec:supp_judge}, editing with the ground-truth ruler, the agent-constructed ruler with the reference ruler, and the agent-constructed ruler without it succeeds on 93, 93, and 87 of the 105 pairs.

\section{More Qualitative Comparisons}
\label{sec:supp_qual}

\Cref{fig:supp_qual} follows the layout of \cref{fig:comparison}.

\end{document}